\documentclass[letterpaper]{article} % DO NOT CHANGE THIS
\usepackage{aaai2027}  % DO NOT CHANGE THIS
\usepackage[hyphens]{url}  % DO NOT CHANGE THIS
\usepackage{graphicx} % DO NOT CHANGE THIS
\usepackage{natbib}  % DO NOT CHANGE THIS AND DO NOT ADD ANY OPTIONS TO IT
\usepackage{caption} % DO NOT CHANGE THIS AND DO NOT ADD ANY OPTIONS TO IT
\usepackage{booktabs}
\usepackage{amsmath, amsthm, amssymb}
\usepackage{enumitem}
\usepackage[capitalize]{cleveref}

\newtheorem{proposition}{Proposition}
\newtheorem{theorem}{Theorem}
\newtheorem{corollary}{Corollary}
\newtheorem{lemma}{Lemma}

\newtheorem{assumption}{Assumption}
\newtheorem{remark}{Remark}
\newtheorem{conjecture}{Conjecture}

\crefname{assumption}{Assumption}{Assumptions}
\Crefname{assumption}{Assumption}{Assumptions}
\crefname{conjecture}{Conjecture}{Conjectures}
\Crefname{conjecture}{Conjecture}{Conjectures}
\crefname{appendix}{Appendix}{Appendices}
\Crefname{appendix}{Appendix}{Appendices}
\newcommand{\E}{\mathbb{E}}
\newcommand{\R}{\mathbb{R}}
\newcommand{\sph}{\mathbb{S}^{d-1}}
\newcommand{\Sg}{\mathcal{S}}
\newcommand{\SG}{\mathcal{S}_{\mathrm{G}}}

\title{When Does SGD Learn a Single Neuron beyond Gaussian Inputs?}
\author{Robin Young}
\affiliations{
University of Cambridge\\
Cambridge, United Kingdom
}

\begin{document}
\maketitle

\begin{abstract}
Much of the theory of how stochastic gradient descent (SGD) learns features assumes Gaussian inputs, under which online SGD learns a single neuron from a number of samples near-linear in the dimension. Does this guarantee survive when the input coordinates are independent but not Gaussian? We show that SGD still learns at the Gaussian rate when the target direction is spread across coordinates, and under symmetric distributions for every target with small $\ell_4$ norm. The analysis combines a componentwise Stein identity, which cancels the leading non-Gaussian dependence between orthogonal projections, with a bound showing that SGD iterates stay spread out over the time scale learning requires, a property conjectured in prior work. For sparse targets the guarantee can fail, for example with Rademacher inputs, where a smooth, strictly increasing activation pushes spherical SGD away from a one-coordinate target.
\end{abstract}

\section{Introduction}

Much of what is understood about how neural networks learn features comes from simplified models whose training dynamics can be analyzed in detail. The simplest is a single neuron $f^*(x)=\sigma(w^{*\top}x)$ with unknown direction $w^*\in\sph$. It has one feature to learn, yet its loss is nonconvex, and whether gradient methods find the feature depends on the interaction between algorithm, activation, and input distribution. For Gaussian inputs this interaction is understood well. The population loss depends on $w$ only through the correlation $\rho=w\cdot w^*$. Hermite expansions diagonalize the dynamics. The information exponent of $\sigma$, the order of its first nonzero Hermite coefficient, governs sharp sample-complexity thresholds for online SGD \citep{benarous2021online,damian2023smoothing,damian2024neural}.

These results share a geometric basis. For Gaussian inputs, projections of $x$ onto orthogonal directions are independent, which makes the gradient factorize and the landscape rotationally symmetric. For every non-Gaussian product distribution, the projections $u=w^\top x$ and $\xi=a^\top x$ onto orthogonal directions $w\perp a$ share coordinates and are dependent, so the loss is not a function of $\rho$ alone. Inputs in practice are rarely Gaussian, and Gaussian-equivalence arguments are often used to carry the Gaussian theory over to them. When is this justified? We analyze it in the simplest setting, a single neuron trained by online SGD on inputs with independent but non-Gaussian coordinates.

\paragraph{Contributions.}
When the target direction is spread across coordinates, online SGD learns the neuron at the Gaussian rate, with a number of samples near-linear in the dimension, for any product distribution with more than four moments (\cref{thm:main}, \cref{app:extensions}). Under symmetric distributions the same holds for every target whose weight is not concentrated on a few coordinates (\cref{thm:symmetric}), and skewness of the coordinates can be traded against sparsity of the target (\cref{thm:skew}).

We use a componentwise form of Stein's identity to cancel the leading non-Gaussian dependence between orthogonal projections, rather than bounding it (\cref{lem:stein}). And SGD keeps its iterates spread across coordinates on its own (\cref{lem:deloc}). \citet{bruna2023beyond} conjectured this property for spherical SGD, and \citet{gheissari2026universality} proved a version for unconstrained SGD with spread targets. We prove it for the spherical update and arbitrary targets over the time scale that learning requires, using an exact linearization of the projection step.

For a one-coordinate target with Rademacher inputs, we construct a smooth, strictly increasing activation for which the learning signal changes sign over a range of correlations and online SGD is pushed away from the target (\cref{prop:traj}). The failure needs both a sparse target and an activation whose derivative is concentrated in a bump. For convex activations the signal provably keeps the right sign for this target (\cref{thm:convex}), and standard activations show no failure numerically.

\section{Related Work}

\paragraph{Gaussian single-index models.}
For Gaussian inputs, \citet{benarous2021online} showed that the information exponent determines the sample complexity of online SGD. \citet{damian2023smoothing} attained the optimal $n=\tilde O(d^{p^*/2})$ by landscape smoothing, and \citet{damian2024neural} reached $n=\tilde\Theta(d)$ via batch reuse \citep[see also][]{ba2022highdimensional,bietti2025gaussianmultiindex,abbe2023leap}. We fix exponent 1, since Gaussian-equivalence heuristics are used most in this regime. There \cref{prop:traj} fails with all other hypotheses intact, which isolates the role of target sparsity.

\paragraph{Beyond Gaussian inputs.}
Monotone single neurons are learnable by gradient methods under broad distributional assumptions \citep{yehudai2020learning,wu2022learning}. For strictly increasing activations, the Euclidean population gradient is aligned with $w-w^*$ under general isotropic inputs \citep{mei2018landscape}, which yields guarantees for gradient descent and online SGD \citep{frei2020agnostic}. Mini-batch SGD on a convex surrogate reaches $\tilde O(d\,\mathrm{polylog}(1/\varepsilon))$ samples, even under adversarial label noise \citep{wang2023robustly}. In these analyses the constants depend on $\inf\sigma'$ and on the input law. We ask a different question, namely whether the Gaussian theory of spherical SGD carries over to product laws, with Gaussian constants. Beyond gradient methods, single neurons and shallow networks are learnable by isotonic, landscape-design, and convex-reformulation algorithms \citep{goel2017reliably,ge2018learning,pilanci2020neural}.

Closest to us, \citet{bruna2023beyond} study single-index models beyond Gaussian data, including product measures. Their multivariate Stein bound controls the error of the Gaussian comparison by $\|w\|_4^2+\|w^*\|_4^2$ (their Proposition~4.16). For SGD under product measures they outline a heuristic argument, which rests on a conjecture that the iterates remain incoherent (their Conjecture~4.18). Compared with their Proposition~4.16, \cref{lem:stein} gives a cancellation rather than an approximation rate, and it needs incoherence of one direction rather than both. \Cref{lem:deloc} proves the conjectured incoherence bound over the time scale of learning (\cref{cor:deloc}). They also treat information exponents $s\le2$ in quasi-symmetric settings, which we do not analyze.

\citet{gheissari2026universality} prove that the ODE scaling limits of online SGD for projective models are universal over product laws when the initialization and the ground-truth vectors are coordinate-delocalized. Their proof shows that delocalization persists along the trajectory of unconstrained SGD at scale $d^{-3/8}$ (their Theorem~4.1). Our setting differs in three ways. We treat the spherical update, \cref{lem:deloc} holds at the scale $\sqrt{\log(dT/\delta)/d}$ for arbitrary targets, and our main results concern targets that are not delocalized, which their hypotheses exclude (\cref{thm:symmetric,thm:skew,thm:convex,prop:traj}). They also show that an initialization aligned with a coordinate breaks the universality of the limiting ODE, whereas in \cref{prop:traj} the target causes the breakdown. The Gaussian-equivalence literature \citep{goldt2020gaussian,goldt2020hidden,refinetti2021classifying,dandi2023universality,refinetti2023neural} and work on dynamical mean-field reductions \citep{goldt2019dynamics,veiga2022phase,arnaboldi2023unifying} establish universality of learning curves for delocalized weights and structured data, all under incoherence conditions.

\paragraph{Stein's method in learning theory.}
Techniques based on Stein's method \citep{stein1972bound} appear in machine learning mainly through kernelized discrepancies and variational inference \citep{liu2016kernelized,chwialkowski2016kernel,liu2016stein}. The zero-bias transform \citep{goldstein1997zerobias,chen2011normal} gives every mean-zero law an absolutely continuous companion satisfying the Stein identity. Applied coordinate by coordinate, it is equivalent at first order to the cumulant expansion used in random matrix theory \citep[Lemma~3.2]{lee2018local}. What we use is its consequence for pairs of orthogonal directions, where the leading term cancels and only one direction needs to be delocalized.

\section{Setup}
\label{sec:setting}

\begin{assumption}[Inputs]
\label{ass:input}
$x=(x_1,\dots,x_d)$ has independent components with $\E x_i=0$, $\E x_i^2=1$, and $|x_i|\le K$ almost surely. Write $\kappa_3^{(i)}=\E x_i^3$ and $\beta_p=\max_i\E|x_i|^p$.
\end{assumption}

Boundedness is used only for concentration along the trajectory, and the results extend to sub-Gaussian and heavy-tailed components with $p>4$ moments (\cref{prop:subg,prop:heavy}). Lemmas about population quantities need only moments.

\begin{assumption}[Activation]
\label{ass:act}
$\sigma\in C^4(\R)$ satisfies (i) $\|\sigma'\|_\infty\le L$, (ii) $(1+|t|)|\sigma^{(k)}(t)|\le L$ for $k=2,3,4$, and (iii) $\sigma'>0$ pointwise, or more generally $m_\sigma:=\inf\E[\sigma'(u)\sigma'(v)]>0$ over the pairs of projections $(u,v)$ to which the theorem is applied.
\end{assumption}

The decay condition (ii) holds for GELU, SiLU, softplus, tanh, and the logistic function since their higher derivatives are polynomials times exponentially decaying factors. It keeps products such as $\sigma\cdot\sigma'''$ bounded although $\sigma$ is unbounded. ReLU fails (ii). Softplus and tanh satisfy (iii) pointwise. GELU and SiLU are not strictly monotone ($\min_t\mathrm{GELU}'(t)=\Phi(-\sqrt2)-\sqrt2\varphi(\sqrt2)\approx-0.129$) and enter through the condition $m_\sigma>0$. For \cref{thm:main} the relevant constant is Gaussian, and the minimum of $\E[\sigma'(u)\sigma'(v)]$ over standard Gaussian pairs with correlation $\rho\in[-\tfrac12,1]$ is $0.158$ for GELU and $0.188$ for SiLU. For strictly increasing activations this condition is automatic, with a bound that holds for every input law and every pair of directions.

\begin{lemma}[Uniform positivity for monotone activations]
\label{lem:msigma}
If $\sigma'>0$ pointwise, then for every pair $(u,v)$ of mean-zero, unit-variance projections,
\[
\E[\sigma'(u)\sigma'(v)] \;\ge\; \tfrac12\Bigl(\min_{|t|\le2}\sigma'(t)\Bigr)^{2} .
\]
\end{lemma}

\begin{proof}
Restrict to $\{|u|\le2,|v|\le2\}$, which has probability at least $\tfrac12$ by Chebyshev and a union bound. On this event the integrand is at least $(\min_{[-2,2]}\sigma')^2$.
\end{proof}

A vector is \emph{$B$-spread} if $\sqrt d\,\|\cdot\|_\infty\le B$. We use spread, incoherent, and delocalized interchangeably. Labels are realizable, $y=\sigma(w^{*\top}x)$ for $w^*\in\sph$. We run online projected SGD, $w_{t+1}=(w_t-\eta g_t)/\|w_t-\eta g_t\|$ with $g_t=(\sigma(u_t)-\sigma(v_t))\sigma'(u_t)\,x_t$, $u_t=w_t^\top x_t$, $v_t=w^{*\top}x_t$, from uniform $w_0$. With $a=(w^*-\rho w)/\sqrt{1-\rho^2}$ and $\xi=a^\top x$, spherical gradient flow obeys $\dot\rho=-\sqrt{1-\rho^2}\,\Sg(w,w^*)$ for the signal
\begin{equation}
\Sg(w,w^*)=\E\bigl[(\sigma(u)-\sigma(v))\,\sigma'(u)\,\xi\bigr] .
\end{equation}
Learning requires $\Sg<0$ along the trajectory. Unlike the Gaussian case, $\Sg$ is a function of the pair $(w,w^*)$, not of $\rho$ alone. Already at $d=2$ there are orthonormal pairs with equal $\rho$ and different signals. With $x_1\sim N(0,1)$, $x_2\sim\mathrm{Unif}(-\sqrt3,\sqrt3)$, and $\sigma=\sin$, the two orderings of the coordinate directions give $-0.443$ and $-0.346$. Our bounds are therefore stated uniformly over explicit classes of pairs $(w,w^*)$, not as functions of $\rho$. A recurring quantity is the generalized first Hermite coefficient $c_1^*=\E[v\,\sigma(v)]$.

\section{Cancellation}
\label{sec:cancel}

Under Gaussian inputs, $u$ and $\xi$ are independent, so the signal depends only on $\rho$. Under a product law they share coordinates, and the question is how far this dependence moves the signal. A quantitative CLT would bound the move by a rate. We show instead that its leading term cancels, using the zero-bias transform, a Stein-type identity available for every mean-zero law.

For a mean-zero, unit-variance variable $X$, the zero-bias transform $X^z$ has density $p^z(t)=\E[X\mathbf{1}\{X>t\}]$ and satisfies $\E[Xg(X)]=\E[g'(X^z)]$ for locally Lipschitz $g$ \citep{goldstein1997zerobias}. Moreover $\E X^z=\tfrac12\E X^3$ and $\E(X^z)^2=\tfrac13\E X^4$. It exists for every law, with no density required, and the Gaussian is its unique fixed point. The zero-bias companion of a Rademacher variable is $\mathrm{Unif}(-1,1)$.

\begin{lemma}[Componentwise cancellation]
\label{lem:stein}
Let \cref{ass:input} hold, let $w,a\in\sph$ with $a\cdot w=0$, and let $h\in C^3$ with bounded $h'',h'''$. Then, with $u=w^\top x$, $\xi=a^\top x$, and $B_w=\sqrt d\,\|w\|_\infty$,
\begin{gather*}
\E[\xi\,h(u)]=\frac12\sum_j a_jw_j^2\kappa_3^{(j)}\,\E[h''(u)]+R,\\
|R|\;\le\; C(1{+}\beta_4)\,\|h'''\|_\infty\,\frac{B_w^2}{d}.
\end{gather*}
Consequently $|\E[\xi h(u)]|\le\tfrac12\beta_3\|h''\|_\infty B_w/\sqrt d+O(B_w^2/d)$.
\end{lemma}

\begin{proof}[Proof sketch]
Condition on $x_{-j}$, the coordinates other than $j$, and apply the zero-bias identity to $x_j$. This gives $\E[x_j h(u)]=w_j\,\E[h'(S_j+w_jX_j^z)]$, where $S_j=\sum_{i\ne j}w_ix_i$ and $X_j^z$ is independent of everything else. Multiply by $a_j$, sum, and insert $\pm\E[h'(u)]$. This produces the term
\begin{equation}
\label{eq:cancel}
\sum_{j} a_j w_j \,\E[h'(u)] \;=\;(a\cdot w)\,\E[h'(u)]\;=\;0 ,
\end{equation}
which vanishes by orthogonality. What remains is a sum of differences $\E[h'(S_j+w_jX_j^z)]-\E[h'(u)]$, each starting at second order with coefficient $\E X_j^z-\E x_j=\kappa_3^{(j)}/2$. The full proof is in \cref{app:zerobias}.
\end{proof}

The cancellation \eqref{eq:cancel} is an algebraic identity valid for every $d$, so only the remainder is asymptotic. Unlike bounds that compare with the Gaussian, it needs only $w$ to be delocalized, which matters at $\rho\approx0$ where $a=w^*$ may be sparse. For symmetric components the leading term vanishes and the lemma yields $O(B_w^2/d)$.

Applying the same identity to the bivariate function $H(u,v)=(\sigma(u)-\sigma(v))\sigma'(u)$ decomposes the signal itself. Using $\partial_vH=-\sigma'(u)\sigma'(v)$, $a\cdot w=0$, and $a\cdot w^*=\sqrt{1-\rho^2}$,
\begin{equation}
\label{eq:decomp}
\Sg(w,w^*)=-\sqrt{1-\rho^2}\;\E[\sigma'(u)\sigma'(v)]\;+\;E ,
\end{equation}
where $E=\sum_ja_j(w_j\Delta_j^u+w^*_j\Delta_j^v)$ is a sum of zero-bias differences of $\partial_uH$ and $\partial_vH$ (\cref{app:symmetric}). In the Gaussian case $E\equiv0$. Every positive result below is a bound on $E$, and the counterexamples of \cref{prop:pairwise,prop:traj} are configurations where $E$ outweighs the first term.

To control the signal uniformly in $\rho$ we compare with the Gaussian signal $\SG(\rho)=-\sqrt{1-\rho^2}\,\E[\sigma'(v)\sigma'(u)]<0$ via a Lindeberg exchange. The exchange must run in a weighted norm, because the test function $F_\rho(s,t)=(\sigma(s)-\sigma(\rho s+\sqrt{1-\rho^2}t))\sigma'(s)t$ has third derivatives of quadratic growth, so $\|F_\rho\|_{C^3}=\infty$ even for GELU.

\begin{lemma}[Weighted Lindeberg]
\label{lem:lindeberg}
Let \cref{ass:input,ass:act} hold and let $w^*\perp w_\perp\in\sph$ be $B$-spread ($\sqrt d\|\cdot\|_\infty\le B$). Then for all $\rho\in[-1,1]$, with $w=\rho w^*+\sqrt{1-\rho^2}w_\perp$,
\[
\bigl|\Sg(w,w^*)-\SG(\rho)\bigr|\;\le\;\frac{C(\sigma)(1+\beta_5)\,B}{\sqrt d}.
\]
\end{lemma}

The proof (\cref{app:lindeberg}) replaces the coordinates by Gaussians one at a time. The zeroth-, first-, and second-order terms cancel at every step. The third-order remainder is weighted by the per-coordinate influence $m_k=w_k^2+a_k^2$, and this influence is a rotational invariant:
\begin{equation}
\label{eq:invariant}
w_k^2+a_k^2\;=\;(w_k^*)^2+(w_{\perp,k})^2 ,
\end{equation}
because $(w,a)$ and $(w^*,w_\perp)$ differ by a rotation of the plane they span. The right side does not depend on $\rho$. The Lindeberg error therefore cannot grow at intermediate correlations, and the bound is uniform over the entire trajectory.

\begin{figure*}[t!]
\centering
\includegraphics[width=\textwidth]{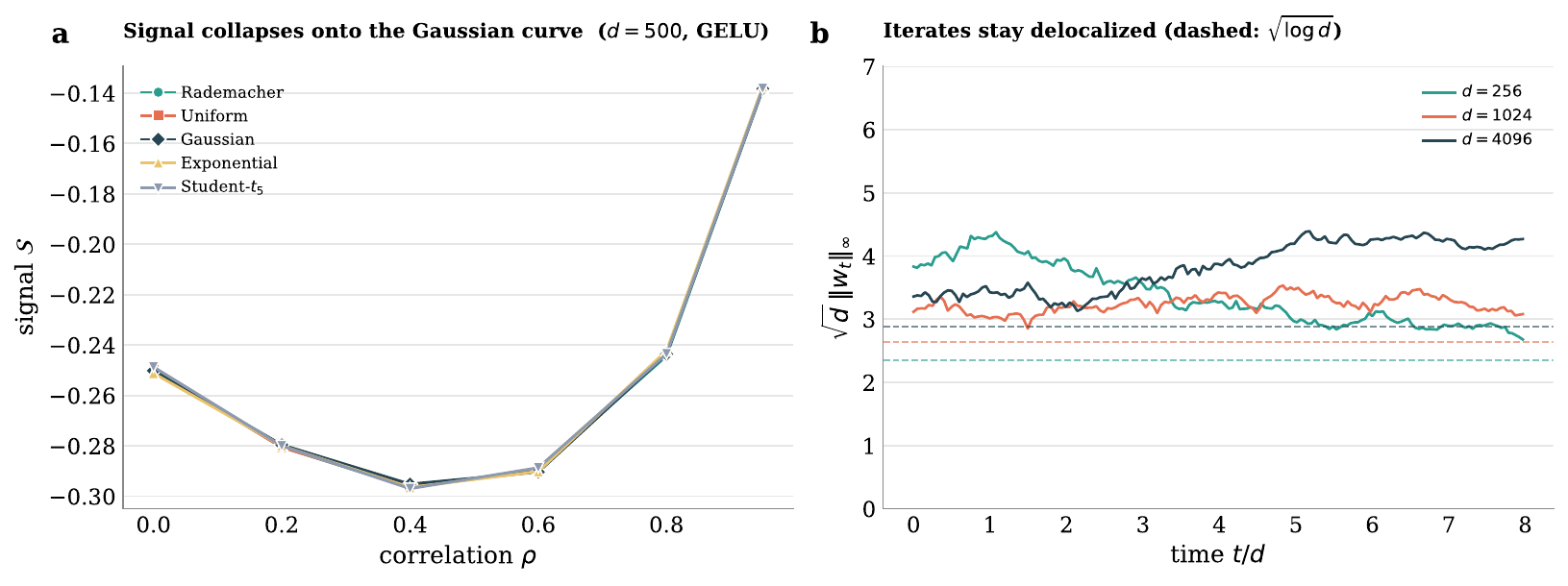}
\caption{Universality and its mechanism. (a)~The empirical signal $\Sg$ for five product laws collapses onto the Gaussian curve, uniformly over the trajectory ($d=500$, GELU; each point $n=10^5$ samples). (b)~Coordinate incoherence $\sqrt d\,\|w_t\|_\infty$ of SGD iterates stays at the initialization scale $\sqrt{\log d}$ (dashed) over the learning horizon, as guaranteed by \cref{lem:deloc}.}
\label{fig:universality}
\end{figure*}

\section{Iterates Stay Delocalized}
\label{sec:deloc}

The bounds of \cref{sec:cancel} are small only when the current iterate $w_t$ is spread across coordinates, so they are useful only if SGD keeps it spread. A uniform initialization is spread with high probability, but nothing obvious stops a few coordinates from growing during training. This section shows that each coordinate grows no faster than the corresponding coordinate of the target allows.

\begin{lemma}[Trajectory delocalization]
\label{lem:deloc}
Let \cref{ass:input,ass:act} hold, $\eta=c/d$, $T=C_Td$, and $\delta\in(0,\tfrac12)$. There is $C^*=C^*(K,L,cC_T)$ such that for $d\ge\mathrm{polylog}(dT/\delta)$, with probability $\ge1-\delta$, simultaneously for all $j\in[d]$ and $t\le T$,
\[
|w_{t,j}| \;\le\; C^*\Bigl(|w_{0,j}|+|w^*_j|+\sqrt{\tfrac{\log(dT/\delta)}{d}}\Bigr).
\]
\end{lemma}

The difficulty is the spherical projection, which couples all coordinates at every step and prevents a direct induction. With predictable weights $q_t=\prod_{s<t}\|w_s-\eta g_s\|$, the projected iteration becomes linear,
\begin{equation}
\label{eq:conj}
q_t\,w_t \;=\; w_0-\eta\sum_{s<t}q_s\,g_s .
\end{equation}
This removes the coupling, one of the two obstructions named by \citet{bruna2023beyond}, so the argument needs no bootstrap and no property of the signal.

\begin{proof}[Proof sketch]
The proof has four steps, with details in \cref{app:deloc}. \emph{Step 1.} The conjugation \eqref{eq:conj} is an identity, so the projected iteration becomes a linear recursion with predictable scalar weights $q_t$. \emph{Step 2.} The weights stay within constant factors of $1$. With $r_t=\|w_t-\eta g_t\|$ the normalization at step $t$, the sum $\sum_t|\log r_t|$ has conditional mean $O(\eta T)=O(1)$, and by Freedman's inequality it stays of that order. A worst-case bound would give $\mathrm{polylog}$, which would not suffice. \emph{Step 3.} A Taylor expansion in the single coordinate $x_{t,j}$ gives
\[
\bigl|\E[g_{t,j}\mid\mathcal F_t]\bigr| \;\le\; C_g\bigl(|w_{t,j}|+|w^*_j|\bigr)+CKL^2d^{-1/2},
\]
so the drift of coordinate $j$ depends only on $|w_{t,j}|$ and $|w^*_j|$. \emph{Step 4.} The martingale part is $O(\sqrt{\log(dT/\delta)/d})$ by Freedman, and a discrete Gr\"onwall argument completes the proof with an amplification factor $e^{O(\eta T)}$, a dimension-free constant.
\end{proof}

\begin{corollary}
\label{cor:deloc}
In the setting of \cref{lem:deloc}, the following hold with probability $\ge1-2\delta$. (i)~From uniform $w_0$ and $B$-spread $w^*$, $\max_{t\le T}\|w_t\|_4^2\le C\bigl(B+\sqrt{\log(dT/\delta)}\bigr)/\sqrt d$. (ii)~For arbitrary $w^*$ and every $j\notin\mathrm{supp}(w^*)$, $\max_{t\le T}|w_{t,j}|\le C\sqrt{\log(dT/\delta)/d}$.
\end{corollary}

Part (i) uses $\|w\|_4^2\le\|w\|_\infty$ on the sphere. For flow time $\eta T=O(1)$, which is what information exponent 1 requires, this is the incoherence bound conjectured by \citet{bruna2023beyond}. The analysis of sparse targets uses part (ii). Off-support coordinates stay at the initialization scale while on-support coordinates grow to their targets (\cref{fig:universality}b). The lemma applies verbatim to any projected iteration $w_{t+1}=\Pi_{\sph}(w_t-\eta\,h(u_t,v_t)x_t)$ with $|h(u,v)|\le L^2|u-v|$, such as Oja's rule for streaming PCA.

\section{Main Results}
\label{sec:results}

The pieces now combine as in the Gaussian analysis. The change in $\rho_t$ at each step is driven by the signal $\Sg(w_t,w^*)$. \Cref{lem:deloc} keeps $w_t$ spread, so \cref{lem:lindeberg} keeps the signal close to its Gaussian value along the whole trajectory. SGD then escapes the uninformative region near $\rho=0$ as it would under Gaussian inputs, and converges once it reaches the strongly convex region around $w^*$.

\begin{theorem}[Incoherent targets, general product laws]
\label{thm:main}
Let \cref{ass:input,ass:act} hold, let $w^*$ be $B$-spread, and fix $A>0$. For $d\ge d_0(\sigma,K,B,A)\,\mathrm{polylog}(d/\varepsilon)$, run projected SGD with $\eta=c/d$ from uniform $w_0$ for $T=O\bigl(d\,\alpha_{\min}^{-1}+\kappa\,d\log(1/\varepsilon)\bigr)$ steps. With probability $1-O(d^{-A})$ over the initialization and the first $T_1=O(d\,\alpha_{\min}^{-1})$ samples, SGD reaches $\rho_t\ge1-\delta_\rho$ within $T_1$ steps, and conditionally on this, $\E\|w_T-w^*\|^2\le\varepsilon$ over the remaining samples.
\end{theorem}

Here $\delta_\rho\in(0,\tfrac14]$ is a fixed margin below correlation $1$, small enough for strong convexity near $w^*$, $\alpha_{\min}:=\min_{-1/2\le\rho\le1-\delta_\rho}\sqrt{1-\rho^2}\,|\SG(\rho)|$ is the smallest Gaussian signal on that range, bounded below through \cref{lem:msigma}, and $\kappa$ is a condition number for the strongly convex phase (\cref{app:sgd}). \Cref{app:sgd} states the conditioning on the stopping time.

\begin{proof}[Proof sketch]
The projected update gives
\begin{equation}
\label{eq:onestep}
\rho_{t+1}=\frac{\rho_t-\eta\,h_tv_t}{r_t},
\qquad h_t=(\sigma(u_t)-\sigma(v_t))\,\sigma'(u_t).
\end{equation}
Taking conditional expectations and using $v_t-\rho_tu_t=\sqrt{1-\rho_t^2}\,\xi_t$, the first-order terms combine into $-\eta\sqrt{1-\rho_t^2}\,\Sg(w_t,w^*)$, so the normalization turns the raw gradient into the tangential signal. The second-order correction is $O(c^2\eta)$. The escape phase (Phase 1) then uses three facts. \Cref{lem:deloc} keeps the trajectory in the class where \cref{lem:lindeberg} applies, with $B$ inflated to $C(B+\sqrt{\log dT})$. \Cref{lem:lindeberg} gives $\Sg(w_t,w^*)\le\SG(\rho_t)+o(1)\le-\alpha_{\min}/2$ there. By Bernstein's inequality for conditionally sub-exponential martingale increments, the correlation concentrates around its drift. The final phase (Phase 2) uses local strong convexity at $w^*$, $\mu\ge\E[(\sigma'(g))^2]-O(\beta_3B/\sqrt d)$, and the strong-growth property $\E[\|P_{w_t}g_t\|^2\mid w_t]\le C_\sigma d\,\mathcal L(w_t)$ of the tangential gradient, giving geometric convergence at constant step size \citep{vaswani2019fast}. Strong convexity also makes the drift point inward on a band below the strongly convex region, and a Bernstein bound on this band keeps the iterate there with probability $1-e^{-\Omega(d)}$. \Cref{app:sgd} has the full proof.
\end{proof}

No condition on $c_1^*$ appears in \cref{thm:main}, because positivity is automatic (\cref{lem:c1}). Its magnitude still matters, since the activation of \cref{prop:traj} has $c_1^*>0$ vanishingly small yet fails for a sparse target, so no positivity condition alone can replace target incoherence.

Each step consumes one fresh sample, so $n=O(d\,\mathrm{polylog}(d/\varepsilon))$ samples suffice. This is within polylogarithmic factors of the information-theoretic $\Theta(d)$ and matches the Gaussian rate \citep{benarous2021online}, without the batch reuse that helps at higher exponents \citep{damian2024neural,dandi2024benefits,arnaboldi2024repetita}.

For symmetric laws the incoherence requirement weakens to a dimension-free condition.

\begin{theorem}[Symmetric laws, $\ell_4$-incoherent targets]
\label{thm:symmetric}
Let \cref{ass:input,ass:act} hold with symmetric components ($\kappa_3^{(i)}=0$). There is $c_0(\sigma,K,\delta_\rho)>0$ such that if $\|w^*\|_4^4\le c_0$, the conclusion of \cref{thm:main} holds, with no $B$-spread requirement and no assumption on $c_1^*$.
\end{theorem}

\begin{proof}[Proof sketch]
For symmetric components the skewness term of \cref{lem:stein} vanishes, and each zero-bias difference in $E$ starts at second order, with $|\Delta_j^\bullet|\le C(w_j^2+(w^*_j)^2)$. Along the trajectory, \cref{lem:deloc} gives $|w_{t,j}|\le C(|w^*_j|+\sqrt{\log(dT/\delta)/d})$, and the error splits:
\begin{equation}\label{eq:split}
|E|\;\le\;\underbrace{C\,\mathrm{polylog}\cdot d^{-1/2}}_{j\notin\mathrm{supp}(w^*)}\;+\;\underbrace{\frac{C\,\|w^*\|_4^4}{\sqrt{1-\rho^2}}}_{j\in\mathrm{supp}(w^*)}\; .
\end{equation}
The condition $\|w^*\|_4^4\le c_0$ keeps the right side below $\tfrac12\sqrt{1-\rho^2}\,m_\sigma$, so \eqref{eq:decomp} stays negative. The two phases then proceed as before (\cref{app:symmetric}).
\end{proof}

The condition is dimension-free. Any target equidistributed over $k\ge1/c_0$ coordinates qualifies, for a constant $k$ independent of $d$. No assumption on $c_1^*$ is needed because positivity is automatic.

\begin{lemma}[$c_1^*>0$ is a theorem]
\label{lem:c1}
For any product law with $\beta_4<\infty$, any $w^*\in\sph$, and $\sigma'>0$ pointwise,
\[
c_1^*=\sum_j (w_j^*)^2\,\E\bigl[\sigma'(v^{(j,z)})\bigr] \;\ge\;\tfrac12\!\!\min_{|t|\le R(\beta_4)}\!\sigma'(t)\;>\;0,
\]
where $v^{(j,z)}$ is $v$ with $x_j$ replaced by its zero-bias version, and $R(\beta_4)$ depends only on $\beta_4$.
\end{lemma}

\begin{proof}[Proof sketch]
The componentwise zero-bias identity with $g=\sigma$ gives $\E[x_j\,\sigma(v)]=w^*_j\,\E[\sigma'(v^{(j,z)})]$. Multiplying by $w^*_j$ and summing gives the identity. Each term is bounded below by Markov's inequality, since $\E[(v^{(j,z)})^2]\le1+\beta_4/3$. The full proof is in \cref{app:symmetric}.
\end{proof}

Asymmetric laws admit the same statement when the skewness on the support of the target is small. Write $S^*=\mathrm{supp}(w^*)$ and, for $R>0$, $\Lambda_\sigma(R)=\max_{|\alpha|=2}\sup_{u\in\R,\,|v|\le R}|D^\alpha H(u,v)|$. Under \cref{ass:act}(ii), $\Lambda_\sigma(R)\le C(L,|\sigma(0)|)(1+R)$, and the growth comes only from the factor $\sigma(u)-\sigma(v)$ in $\partial_u^2H$ (\cref{rem:admiss}).

\begin{theorem}[Small skewness]
\label{thm:skew}
Let \cref{ass:input,ass:act} hold, $|S^*|\le k$, and $\|w^*\|_4^4\le c_0$. There is $C_{\mathrm{sk}}=C_{\mathrm{sk}}(K,L,cC_T)$ such that if $\max_{i\in S^*}|\kappa_3^{(i)}|\cdot\Lambda_\sigma(K\sqrt k)\le\delta_\rho\,m_\sigma/C_{\mathrm{sk}}$, the conclusion of \cref{thm:main} holds for $w^*$.
\end{theorem}

\begin{proof}[Proof sketch]
For asymmetric components the zero-bias differences in \eqref{eq:decomp} start at first order, with coefficients $\kappa_3^{(j)}/2$ by the moment identities of \cref{lem:zb}. The first Taylor coefficient in coordinate $x_j$ is the directional derivative $w_j^2\partial_u^2H+2w_jw^*_j\partial_u\partial_vH+(w^*_j)^2\partial_v^2H$. We split the sum over the support of $w^*$. Off-support coordinates are delocalized by \cref{lem:deloc} and contribute $O(\beta_3\,\mathrm{polylog}/\sqrt d)$. On the support the argument satisfies $|v|\le K\|w^*\|_1\le K\sqrt k$, so each first-order term is at most $2(w_j^2+(w^*_j)^2)\Lambda_\sigma(K\sqrt k)$. Summing against $|a_j|$ and using $\|w^*\|_3^3\le1$, the displayed condition keeps the total below half of the Gaussian signal. The fourth-order remainder is handled as in \cref{thm:symmetric} through $\|w^*\|_4^4\le c_0$. The full proof is in \cref{app:symmetric}.
\end{proof}

The condition is checkable, since $\Lambda_\sigma(K\sqrt k)$ depends only on the activation and the support size, $\kappa_3^{(i)}$ only on the law. It trades off the support size, the skewness of the law, and the curvature of the activation. For near-linear activations, $\Lambda_\sigma$ is small and the condition holds with room to spare at any fixed $k$. For the centered exponential ($\kappa_3=2$), the measured signal tracks the Gaussian curve at every tested correlation (\cref{app:experiments}), suggesting the condition is far from tight.

\begin{figure*}[t!]
\centering
\includegraphics[width=\textwidth]{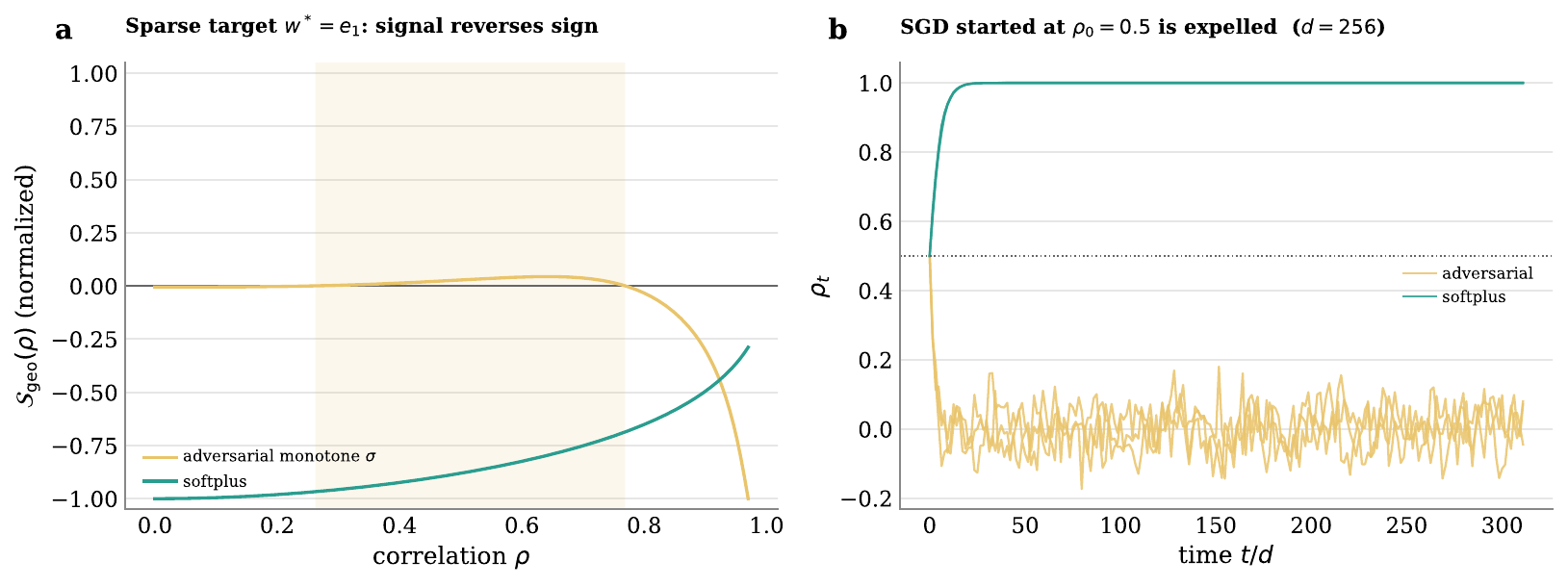}
\caption{Breakdown for sparse targets ($w^*=e_1$, Rademacher). (a)~Geodesic signal for the activation of \cref{prop:traj}: positive (repelling, shaded) on $\rho\in[0.30,0.76]$, vs softplus (negative throughout). (b)~Online SGD from $\rho_0=0.5$ is expelled to $\rho\approx0$ with the adversarial activation and converges immediately with softplus.}
\label{fig:breakdown}
\end{figure*}

\section{Sparse Targets Break Universality}
\label{sec:sharp}

The positive results need a target that is spread, or at least has small $\ell_4$ norm. For a sparse target, the projection $v=w^{*\top}x$ stays far from Gaussian, and for discrete inputs it takes only a few values, so the comparison of \cref{lem:lindeberg} no longer applies. The question is whether the signal can then actually change sign. It can, so the condition $\|w^*\|_4^4\le c_0$ in \cref{thm:symmetric} cannot be dropped for the class of activations in \cref{ass:act}. The obstruction appears already for a single pair of directions.

\begin{proposition}[No spread-free signal bound]
\label{prop:pairwise}
Let $x\in\{-1,1\}^2$ be Rademacher, $c=\cos\tfrac\pi6$, $s=\sin\tfrac\pi6$, $w=(c,s)$, $w^*=(-s,c)$ (so $\rho=0$), and $\sigma(t)=0.05\,t+\Phi\bigl(\tfrac{t-(c+s)}{0.3}\bigr)$. Then $\sigma$ satisfies \cref{ass:act} with $\sigma'>0$, the law is symmetric, and
\[
\Sg(w,w^*)\;=\;+0.0580\ldots\;>\;0 .
\]
\end{proposition}

The value is a four-atom sum (\cref{app:counter}), dominated by the sign pattern $(+,+)$, where $(u,v)=(c{+}s,\,c{-}s)$ satisfies $0<v<u$:
\begin{equation}
\label{eq:atom}
\begin{split}
\tfrac14\bigl(\sigma(c{+}s)-\sigma(c{-}s)\bigr)\,\sigma'(c{+}s)\,(c{-}s)
&\approx\tfrac14\cdot\tfrac12\cdot\tfrac{\varphi(0)}{0.3}\,(c{-}s)\\
&\approx0.06 .
\end{split}
\end{equation}
The positive contribution comes from the bump of $\sigma'$ meeting $\xi=v>0$, while the small slope $\sigma'\approx0.05$ away from the bump damps the other three atoms. In the error decomposition \eqref{eq:decomp}, this is a configuration where $E$ is of constant order and outweighs $-\sqrt{1-\rho^2}\,m_\sigma$. The counterexample persists for continuous symmetric inputs, for example uniform components with a sharper bump. \Cref{app:counter} shows that the population gradient flow in the plane of this pair has a stable fixed point at $\rho\approx-0.45$, away from $w^*$.

Such failures are not confined to configurations that SGD never visits. When the iterate is delocalized away from the target, the signal approaches a one-dimensional limit, the geodesic signal. For $w=\rho w^*+\sqrt{1-\rho^2}w_\perp$ with $w_\perp$ spread, the CLT in the $w_\perp$-direction gives
\begin{equation}
\label{eq:geo}
\Sg_{\rm geo}(\rho)=\E\bigl[(\sigma(u)-\sigma(v))\,\sigma'(u)\,(\sqrt{1-\rho^2}\,v-\rho g)\bigr],
\end{equation}
with $u=\rho v+\sqrt{1-\rho^2}g$ and $g\sim N(0,1)$ independent of $v$. Equivalently, with the geodesic loss $\mathcal L(\rho)=\tfrac12\E[(\sigma(u)-\sigma(v))^2]$, the chain rule gives $\Sg_{\rm geo}=\sqrt{1-\rho^2}\,\mathcal L'(\rho)$, so a positive signal is an increasing branch of the one-dimensional geodesic loss.

\begin{figure}[t]
\centering
\includegraphics[width=\columnwidth]{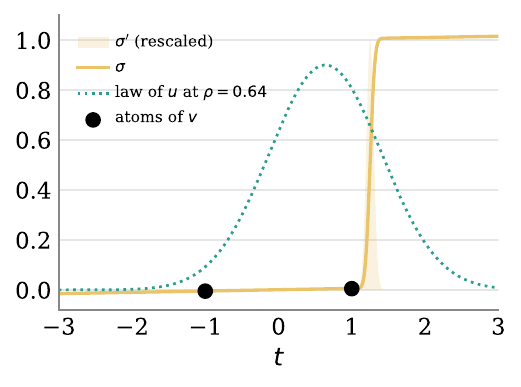}
\caption{Anatomy of the counterexample (\cref{prop:traj}). Both atoms of $v$ (dots) sit on flat parts of $\sigma$, so $c_1^*=0.005$ is positive but tiny. The mass of $\sigma'$ (shaded) is localized at $t=1.25$ where the bulk of $u=\rho v+\sqrt{1-\rho^2}\,g$ (dotted) crosses at intermediate $\rho$, with the repelling orientation. A convex activation cannot produce this profile (\cref{thm:convex}).}
\label{fig:anatomy}
\end{figure}

\begin{proposition}[Failure on the trajectory class]
\label{prop:traj}
Let $x$ be Rademacher, $w^*=e_1$, and $\sigma(t)=0.005\,t+\Phi\bigl(\tfrac{t-1.25}{0.05}\bigr)$. Then $\sigma$ satisfies \cref{ass:act} with $\sigma'>0$ and $c_1^*=0.005>0$. Nevertheless,
(i) $\Sg_{\rm geo}(\rho)>0$ for all $\rho\in[0.30,\,0.76]$, with $\Sg_{\rm geo}(0.64)=+0.0078$, and
(ii) for $\eta=c/d$ with $c\le c_0$ and $d\ge d_0\,\mathrm{polylog}(d/\delta)$, online SGD from any $w_0$ with $\rho_0\in[1/3,\,0.7]$ whose component off the support of $w^*$ is incoherent is expelled. With probability $1-\delta-e^{-\Omega(d)}$, $\rho_t\le0.76$ for all $t\le C_Td$, and $\rho_t\le0.4$ from step $O(d)$ on.
\end{proposition}

Part (i) is a one-dimensional Gaussian integral of an explicit function. Interval arithmetic certifies the sign on the whole band and $\Sg_{\rm geo}(0.64)$ to within $10^{-16}$. Part (ii) applies the trajectory argument of \cref{thm:main} with the drift reversed. Delocalization holds for any target, a conditional CLT reduces the signal to the profile of (i), and the certified band acts as a barrier for the drift (\cref{app:counter}). \Cref{fig:breakdown} shows the expulsion at $d=256$. \Cref{fig:anatomy} shows why sparse targets differ. The activation is designed to make the first-moment signal $c_1^*$ small. Both atoms of $v$ sit on the flat part of $\sigma$, so $c_1^*$ is small though \cref{lem:c1} keeps it positive. Meanwhile $\sigma'$ is concentrated in a window that the Gaussian bulk of $u$ crosses at intermediate $\rho$, in the direction that pushes $\rho$ down. For a delocalized target the same construction fails. Then $v$ is approximately Gaussian, its mass spreads over the window, and \cref{lem:lindeberg} brings the signal back to the Gaussian curve. From uniform initialization, SGD with this activation barely moves, since the initial drift is proportional to $c_1^*$, and the repelling band stops any excursion. The failure concerns the normalized update and the Gaussian rate. Since $\sigma'\ge0.005$, the Euclidean gradient satisfies $\langle\nabla\mathcal L(w),w-w^*\rangle\ge(0.005)^2\|w-w^*\|^2$ under any isotropic law, so unconstrained SGD still learns this target, but with constants far from the Gaussian ones.

The construction needs $\sigma'$ to be concentrated in a bump, which is impossible for a convex activation, and a search over random convex activations on two sparse-target families found no sign reversal (\cref{app:convex}). Standard activations do not reverse the signal either. For $w^*=e_1$ under Rademacher inputs, $\Sg_{\rm geo}<0$ on $[0,0.999]$ for tanh, the logistic function, erf, GELU, SiLU, softplus, and ReLU, and for their rescalings $\sigma(kt)$ over $k\in[\tfrac14,32]$.

\begin{conjecture}
\label{conj:convex}
For symmetric product laws and strictly monotone convex $\sigma$ (e.g.\ softplus), $\Sg_{\rm geo}<0$ on $[0,1)$ for every $w^*$, and sparse targets are learnable at the rate of \cref{thm:main}.
\end{conjecture}

\begin{theorem}[Convexity restores the signal on Rademacher inputs]
\label{thm:convex}
Let $x$ be Rademacher, $w^*=e_1$, and let $\sigma$ be nondecreasing and convex with $\sup\sigma'<\infty$ and $\sigma(1)>\sigma(-1)$. Then, with $a:=\inf\sigma'\ge0$, we have $\Sg_{\rm geo}(\rho)\le-a^2\sqrt{1-\rho^2}$ and $\Sg_{\rm geo}(\rho)<0$ for every $\rho\in[0,1)$. This includes ReLU. If $\sigma$ also satisfies \cref{ass:act}, online SGD learns $w^*$ at the rate of \cref{thm:main}.
\end{theorem}

\begin{proof}[Proof sketch]
Integration by parts turns the signal into a quadratic form in the increments of $\sigma$ against the explicit weight $[(1{+}\rho^2)u-\rho u^2-\rho^3]f(u)$, with $f$ the $N(\rho,1-\rho^2)$ density. The counterexamples concentrate the increments of $\sigma$ where this weight is positive, which convexity forbids. Writing $\sigma$ as a mixture of ramps reduces the claim to the negativity of an explicit kernel, which follows from a trapezoid inequality for $\varphi$ and a truncated-mean inequality. Learnability follows as in \cref{prop:traj}(ii) with the drift reversed. The full proof is in \cref{app:convex}.
\end{proof}

\section{Numerical Verification}
\label{sec:numerics}

\Cref{app:experiments} verifies each theorem statement numerically. The signal at $\rho=0$ matches the prediction $-\E[\sigma'(g)]\cdot c_1^*$ to within $0.5\%$ across five input laws for $d\ge100$ (\cref{tab:signal}), and at $d=10$ the deviations are the moment corrections of \cref{lem:stein}. The skewness functional matches centered-exponential inputs within Monte Carlo error, and the delocalization bound is flat in $t$ and scales as $\sqrt{\log d}$ (\cref{fig:universality}b).

\section{Discussion}
\label{sec:discussion}

Gaussian universality of single-neuron SGD thus holds for $\ell_4$-incoherent targets and can fail for sparse ones. Whether it fails depends on whether $\sigma'$ can concentrate its mass near the atoms of the target projection. ReLU fails our decay condition, because applying the Stein argument to $h=\sigma\sigma'$ produces $h''=\delta_0$, a point evaluation of a density rather than a bounded integral. Handling it likely requires smoothness of the law rather than of the activation. Higher information exponents require delocalization over horizons $\eta T\gg1$, where our Gr\"onwall bound degrades gracefully but no longer gives the conjectured rate. The full conjecture of \citet{bruna2023beyond} appears to require controlling the sign of the drift, not only its size. \Cref{thm:convex} settles the simplest sparse case, a one-coordinate target with Rademacher inputs, where convexity alone guarantees learning. Extending it to other sparse targets and to general symmetric laws would close \cref{conj:convex} (\cref{rem:generalv}).

Gaussian-equivalence heuristics are trustworthy while the directions involved stay incoherent, and \cref{lem:deloc} shows that SGD preserves incoherence on its own, so no separate assumption is needed. When a direction concentrates on few coordinates, the heuristics can fail dynamically, not just in the constants (\cref{prop:traj}). We expect the combination of cancellation and delocalization to carry over to other models. For multi-index targets spanning an $r$-dimensional subspace, the per-coordinate influence generalizes to $\|Pe_k\|^2$, with $P$ the projection onto the subspace and $\sum_k\|Pe_k\|^2=r$, independent of the basis as in \eqref{eq:invariant}, and the componentwise zero-bias identity does not depend on $r$ at all.

Quantities that depend on the input law, such as $c_1^*$, can be nonzero yet vanishingly small. For $\sigma=h_3$, the third Hermite polynomial, under Rademacher inputs, $c_1^*=\sum_j(w_j^*)^4(\E x_j^4-3)=-\Theta(1/d)$, so rate statements must track their scale, not merely their sign. On the hypercube the natural orthogonal system is Walsh--Fourier, and leap-complexity refinements \citep{abbe2023leap} are the right language for such degeneracies.

We discuss a couple of limitations, namely the model is a single neuron without bias, the link function is known and equal to the learned activation, and multi-neuron dynamics are not covered. Additive label noise, sub-Gaussian components, and heavy-tailed components with $p>4$ moments are handled in Appendix~H. Below four moments the rate question is open. The analysis covers information exponent 1 and smooth activations, and success probabilities are polynomial in $d$.

\section*{Acknowledgments}
The author thanks the Cambridge Trust for its support and the anonymous reviewers for comments that improved the paper.

\bibliography{aaai2027}

\appendix
% Number appendix results, tables, figures and equations by appendix letter (Lemma A.1, Table I.1, ...)
\counterwithin{lemma}{section}
\counterwithin{proposition}{section}
\counterwithin{theorem}{section}
\counterwithin{corollary}{section}
\counterwithin{remark}{section}
\counterwithin{definition}{section}
\counterwithin{assumption}{section}
\counterwithin{conjecture}{section}
\counterwithin{table}{section}
\counterwithin{figure}{section}
\counterwithin{equation}{section}
\onecolumn
\crefalias{section}{appendix}
\crefalias{subsection}{appendix}

\section{Zero-Bias Toolbox and Proof of \cref{lem:stein}}
\label{app:zerobias}

\begin{lemma}[Zero-bias transform \citep{goldstein1997zerobias}]
\label{lem:zb}
Let $X$ satisfy $\E X=0$ and $\E X^2=1$. Then
\[
p^z(t):=\E[X\,\mathbf{1}\{X>t\}]
\]
is a probability density. The variable $X^z\sim p^z$ satisfies
\[
\E[Xg(X)]=\E[g'(X^z)]
\]
for every locally Lipschitz $g$ with $\E|Xg(X)|<\infty$, and its first two moments are
\[
\E[X^z]=\tfrac12\,\E[X^3],
\qquad
\E[(X^z)^2]=\tfrac13\,\E[X^4] .
\]
\end{lemma}

The moment identities follow from the defining relation with $g(x)=x^2/2$ and $g(x)=x^3/3$. The transform exists for every law with no density required, and $p^z$ vanishes outside the convex hull of the support of $X$, so $|X|\le K$ a.s.\ implies $|X^z|\le K$. Two examples recur in this paper:
\begin{itemize}
\item The standard Gaussian is the unique fixed point, $X^z\stackrel{d}{=}X$.
\item For Rademacher $X$, one has $X^z\sim\mathrm{Unif}(-1,1)$, since $\E[Xg(X)]=\tfrac12\bigl(g(1)-g(-1)\bigr)=\tfrac12\int_{-1}^1g'$.
\end{itemize}

\paragraph{\cref{lem:stein} (restated).}
\emph{Let \cref{ass:input} hold, let $w,a\in\sph$ with $a\cdot w=0$, and let $h\in C^3$ with bounded $h'',h'''$. Then, with $u=w^\top x$, $\xi=a^\top x$, and $B_w=\sqrt d\,\|w\|_\infty$,}
\[
\E[\xi\,h(u)]=\frac12\sum_j a_jw_j^2\kappa_3^{(j)}\,\E[h''(u)]+R,
\qquad
|R|\le C(1+\beta_4)\,\|h'''\|_\infty\sum_j|a_j||w_j|^3
\le \frac{C(1+\beta_4)\,\|h'''\|_\infty\,B_w^2}{d}.
\]

\begin{proof}
\textbf{Step 1: componentwise identity.}
Fix $j$ and write
\[
u=w_jx_j+S_j,
\qquad
S_j=\sum_{i\ne j}w_ix_i \perp\!\!\!\perp x_j .
\]
Let $X_j^z$ have the zero-bias law of $x_j$, drawn independently of $x_{-j}$ (the coordinates other than $j$). For each fixed value $s$ of $S_j$, apply \cref{lem:zb} to $g(\tau)=h(w_j\tau+s)$. Integrability holds because $h$ has at most quadratic growth and $\beta_3<\infty$. Integrating over the law of $S_j$ gives
\[
\E[x_j\,h(u)] \;=\; w_j\,\E\bigl[h'(S_j+w_jX_j^z)\bigr].
\]

\textbf{Step 2: cancellation.}
Multiply by $a_j$, sum over $j$, and insert $\pm\,\E[h'(u)]$:
\[
\E[\xi h(u)]
=\underbrace{\Bigl(\sum_j a_jw_j\Bigr)}_{=\,a\cdot w\,=\,0}\E[h'(u)]
\;+\;\sum_j a_jw_j D_j ,
\qquad
D_j:=\E\bigl[h'(S_j+w_jX_j^z)\bigr]-\E\bigl[h'(S_j+w_jx_j)\bigr].
\]
The first term vanishes because $a\perp w$. The cancellation is an algebraic identity, valid for every $d$.

\textbf{Step 3: Taylor comparison.}
For $Y\in\{X_j^z,\,x_j\}$, expand
\[
h'(S_j+w_jY)=h'(S_j)+w_jY\,h''(S_j)+\tfrac12w_j^2Y^2\,h'''(\zeta) .
\]
Take expectations and subtract, and the zeroth-order terms cancel. By the moments of \cref{lem:zb},
\[
D_j=\frac{w_j\,\kappa_3^{(j)}}{2}\,\E[h''(S_j)]+R_j,
\qquad
|R_j|\le \tfrac12\,w_j^2\,\|h'''\|_\infty\Bigl(\tfrac{\beta_4^{(j)}}{3}+1\Bigr).
\]

\textbf{Step 4: assembly.}
Recenter the coefficient using
\[
\bigl|\E[h''(S_j)]-\E[h''(u)]\bigr|\le\|h'''\|_\infty\,|w_j| .
\]
Summing over $j$, and using $|\kappa_3^{(j)}|\le\beta_3\le1+\beta_4$, gives the displayed identity and remainder. The final bounds follow from
\[
\Bigl|\sum_ja_jw_j^2\kappa_3^{(j)}\Bigr|\le\beta_3\Bigl(\sum_jw_j^4\Bigr)^{1/2}\le\beta_3\,\|w\|_\infty=\frac{\beta_3B_w}{\sqrt d},
\qquad
\sum_j|a_j||w_j|^3\le\|w\|_\infty^2\,\|a\|\,\|w\|=\frac{B_w^2}{d}.
\]
\end{proof}

\begin{remark}[Admissibility of the test functions]
\label{rem:admiss}
Under \cref{ass:act}(ii), the application $h=\sigma\sigma'$ is admissible, since every unbounded factor ($\sigma$, or a Lipschitz difference of values of $\sigma$) is paired with a decaying derivative. For example,
\[
\|(\sigma\sigma')''\|_\infty
=\|3\sigma'\sigma''+\sigma\sigma'''\|_\infty
\le 3L^2+\sup_t\bigl(|\sigma(0)|+L|t|\bigr)\frac{L}{1+|t|}
\le 3L^2+L\bigl(|\sigma(0)|+L\bigr),
\]
For the bivariate $H(u,v)=(\sigma(u)-\sigma(v))\sigma'(u)$ this pairing controls growth in $u$ but not growth in $v$. The mixed and pure-$v$ derivatives $D^\alpha H$ with $2\le|\alpha|\le3$ are bounded by $L^2$, while $\partial_u^2H=3\sigma'\sigma''+(\sigma(u)-\sigma(v))\sigma'''(u)$ and $\partial_u^3H$ contain $(\sigma(u)-\sigma(v))\sigma^{(k)}(u)$, $k=3,4$, bounded only by
\[
\bigl|(\sigma(u)-\sigma(v))\,\sigma^{(k)}(u)\bigr|\;\le\;\bigl(2|\sigma(0)|+L|u|+L|v|\bigr)\frac{L}{1+|u|}\;\le\;C(L,|\sigma(0)|)\,\bigl(1+|v|\bigr).
\]
Every use of these derivatives below averages over $v$, and the bound $\E[1+|v|]\le2$ then suffices (see \cref{app:symmetric}).
\end{remark}

\section{Weighted Lindeberg Exchange and Proof of \cref{lem:lindeberg}}\label{app:lindeberg}

Define the weighted norm
\[
\|F\|_{C^3,\omega}:=\max_{|\alpha|=3}\ \sup_{(s,t)\in\R^2}\frac{|D^\alpha F(s,t)|}{(1+|s|+|t|)^2} .
\]

\begin{lemma}[Weighted Lindeberg exchange]\label{lem:wl}
Let \cref{ass:input} hold, and let $w^*\perp w_\perp\in\sph$ be $B$-spread with
\[
w=\rho w^*+\sqrt{1-\rho^2}\,w_\perp,
\qquad
a=\sqrt{1-\rho^2}\,w^*-\rho\,w_\perp .
\]
For every $F$ with $\|F\|_{C^3,\omega}<\infty$ and every $\rho\in[-1,1]$,
\[
\bigl|\E[F(u,\xi)]-\E[F(g_1,g_2)]\bigr|
\;\le\; C\,(1+\beta_5)\,\|F\|_{C^3,\omega}\,\frac{B}{\sqrt d}\Bigl(1+\frac{B^2}{d}\Bigr),
\]
with $(g_1,g_2)$ independent standard normals.
\end{lemma}

\begin{proof}
Replace coordinates one at a time by independent Gaussians. At step $k$, write
\[
(u,\xi)=(R_{k,1}+\phi_{k,1},\;R_{k,2}+\phi_{k,2}),
\qquad
\phi_k=(w_kx_k,\,a_kx_k),
\qquad
\gamma_k=(w_kg_k',\,a_kg_k'),
\]
with $R_k$ independent of $\phi_k$ and $\gamma_k$. The zeroth-, first-, and second-order Taylor terms cancel because $x_k$ and $g_k'$ share mean, variance, and the cross moment $\E[(w_kx_k)(a_kx_k)]=w_ka_k$. The third-order remainder at step $k$ is bounded by
\[
\tfrac16\max_{|\alpha|=3}\sum_{\chi\in\{\phi_k,\gamma_k\}}
\E\Bigl[\sup_{\theta\in[0,1]}\bigl|D^\alpha F(R_k+\theta\chi)\bigr|\,|\chi|^3\Bigr]
\;\le\;
\tfrac16\,\|F\|_{C^3,\omega}\sum_{\chi}\E\bigl[(1+|R_k|+|\chi|)^2\,|\chi|^3\bigr].
\]
By independence, $(1+|R_k|+|\chi|)^2\le2(1+|R_k|)^2+2|\chi|^2$ and $\E(1+|R_k|)^2\le6$, so
\[
\E\bigl[(1+|R_k|+|\chi|)^2|\chi|^3\bigr]\;\le\;12\,\E|\chi|^3+2\,\E|\chi|^5 .
\]
With $|\phi_k|=|x_k|\sqrt{m_k}$ for $m_k:=w_k^2+a_k^2$, this gives per-step contributions $\le C(1+\beta_5)(m_k^{3/2}+m_k^{5/2})$. The influence $m_k$ is a rotational invariant:
\[
m_k=(\rho w^*_k+\sqrt{1-\rho^2}\,w_{\perp,k})^2+(\sqrt{1-\rho^2}\,w^*_k-\rho\,w_{\perp,k})^2
=(w^*_k)^2+(w_{\perp,k})^2 ,
\]
because $(w,a)$ and $(w^*,w_\perp)$ differ by a rotation of the plane they span. The right side does not depend on $\rho$, which is what makes the bound uniform over the trajectory. Summing with $\sum_km_k=2$ and $\max_km_k\le2B^2/d$,
\[
\sum_km_k^{3/2}\le\frac{2\sqrt2\,B}{\sqrt d},
\qquad
\sum_km_k^{5/2}\le\frac{4\sqrt2\,B^3}{d^{3/2}} ,
\]
which gives the claim.
\end{proof}

\begin{lemma}[$F_\rho$ lies in the weighted class]\label{lem:frho}
Under \cref{ass:act}(i)--(ii), the function $F_\rho(s,t)=(\sigma(s)-\sigma(\rho s+\sqrt{1-\rho^2}t))\,\sigma'(s)\,t$ satisfies
\[
\sup_{\rho\in[-1,1]}\ \|F_\rho\|_{C^3,\omega}\;\le\;C(L,|\sigma(0)|)\;<\;\infty .
\]
\end{lemma}

\begin{proof}
Write $F_\rho=A\cdot B_1\cdot B_2$ with
\[
A(s,t)=\sigma(s)-\sigma(v),\quad v=\rho s+\sqrt{1-\rho^2}\,t,
\qquad
B_1=\sigma'(s),
\qquad
B_2=t .
\]
Every derivative of each factor is bounded uniformly in $\rho$. Derivatives of $A$ involve $\sigma^{(k)}$, $k\ge1$, with chain-rule coefficients in $[-1,1]$ entering only through their moduli. Derivatives of $B_1$ involve $\sigma^{(k)}$, $k\ge2$, and $\partial B_2\in\{0,1\}$. The only unbounded factors are the undifferentiated $A$, of linear growth $|A|\le2L(1+|s|+|t|)$, and $B_2$, also linear. By the Leibniz rule, each third derivative of $F_\rho$ is a sum of products in which at most two factors are undifferentiated. Every term is therefore bounded by $C(L,|\sigma(0)|)(1+|s|+|t|)^2$.
\end{proof}

\cref{lem:lindeberg} of the main text follows by applying \cref{lem:wl} to $F_\rho$, since $\Sg(w,w^*)=\E[F_\rho(u,\xi)]$ and $\SG(\rho)=\E[F_\rho(g_1,g_2)]$.

\section{Trajectory Delocalization and Proof of \cref{lem:deloc}}
\label{app:deloc}

We use the notation
\[
h_t=(\sigma(u_t)-\sigma(v_t))\,\sigma'(u_t),\qquad
g_t=h_tx_t,\qquad
r_t=\|w_t-\eta g_t\|,\qquad
\eta=\frac cd,\qquad
T=C_Td,
\]
and $\mathcal F_t$ for the $\sigma$-algebra generated by $w_0,x_0,\dots,x_{t-1}$. Set $L:=\max_{1\le k\le3}\|\sigma^{(k)}\|_\infty$. Only $\sigma',\sigma'',\sigma'''$ enter, so $\sigma$ may be unbounded.

\paragraph{Step 0: truncation.}
Set
\[
\vartheta:=K\sqrt{2\log(16T/\delta)},
\qquad
\hat h_t:=h_t\,\mathbf 1\{|u_t|\le\vartheta,\ |v_t|\le\vartheta\},
\]
and let $(\hat w_t)$ be the projected iteration driven by $\hat g_t=\hat h_tx_t$ from the same $w_0$ and the same samples. Since $\|w_t\|=1$ deterministically, $u_t$ is conditionally a bounded-coefficient sum, and Hoeffding gives
\[
\Pr\bigl(|u_t|>\vartheta\ \big|\ \mathcal F_t\bigr)\le\frac{\delta}{8T},
\]
and likewise for $v_t$. On the event $E_{\mathrm{tr}}$ that no truncation triggers before $T$ (probability $\ge1-\delta/4$), induction gives $\hat w_t=w_t$ for all $t\le T$. It therefore suffices to bound the truncated process, and we drop the hats. From now on
\[
|h_t|\le\bar h:=2L^2\vartheta \quad\text{a.s.},
\]
while conditional moment bounds use only $\E[\,\cdot\,\mathbf 1]\le\E[\,\cdot\,]$ for nonnegative integrands.

\paragraph{Step 1: conjugation.}
Define predictable weights $q_0:=1$, $q_{t+1}:=q_tr_t$, and set $Y_t:=q_tw_t$. Then
\[
Y_{t+1}=q_tr_t\cdot\frac{w_t-\eta g_t}{r_t}=Y_t-\eta\,q_tg_t,
\qquad\text{hence}\qquad
Y_t=w_0-\eta\sum_{s<t}q_s\,g_s .
\]
The spherical projection is now encoded in the scalar process $(q_t)$, and each $q_s$ is $\mathcal F_s$-measurable.

\paragraph{Step 2: the weights stay in a constant window.}
Write $r_t^2=1+z_t$ with
\[
z_t=-2\eta\,h_tu_t+\eta^2h_t^2\|x_t\|^2 .
\]
By Step 0, $|h_tu_t|\le2L^2\vartheta^2$ and $\|x_t\|^2\le K^2d$, so $|z_t|\le\tfrac12$ once $d\ge8cL^2\vartheta^2(1+cL^2K^2)$, and then $|\log r_t|\le|z_t|$. Conditionally,
\[
\E\bigl[|h_tu_t|\ \big|\ \mathcal F_t\bigr]\le 2L^2,
\qquad
\E\bigl[h_t^2\ \big|\ \mathcal F_t\bigr]\le L^4\|w_t-w^*\|^2\le4L^4 ,
\]
using $\E[u_t^2\mid\mathcal F_t]=\|w_t\|^2=1$ and Cauchy--Schwarz. Second conditional moments are bounded by $C_0L^4K^2$ via $\E[u_t^4\mid\mathcal F_t]\le3+K^2$. Freedman's inequality applied to the two compensated sums, with increments bounded by $2\bar h\vartheta$ and $\bar h^2$, gives with probability $\ge1-\delta/4$ (for $d$ above a $\mathrm{polylog}$ threshold)
\[
\sum_{t<T}|h_tu_t|\le4L^2T,
\qquad
\sum_{t<T}h_t^2\le8L^4T .
\]
On this event,
\[
\sum_{t<T}|\log r_t|\;\le\;\sum_{t<T}|z_t|
\;\le\;2\eta\cdot4L^2T+\eta^2K^2d\cdot8L^4T
\;=\;8cC_TL^2+8c^2C_TK^2L^4\;=:\;\Lambda ,
\]
a constant depending only on $(K,L,cC_T)$. Hence $q_t\in[e^{-\Lambda},e^{\Lambda}]$ for all $t\le T$. A worst-case, non-probabilistic bound on $\sum_t|z_t|$ would give $\mathrm{polylog}$ instead of a constant, and the final amplification $e^{\Lambda}$ would become polynomial in $d$, so concentration at the $O(\eta T)$ mean is essential. Define the stopping time $\tau_q:=\min\{t:q_t\notin[e^{-\Lambda},e^{\Lambda}]\}$ and $E_q:=\{\tau_q>T\}$. We have shown $\Pr(E_q^c)\le\delta/4$.

\paragraph{Step 3: coordinatewise drift.}
Fix $j$ and set $\bar g_{t,j}:=\E[h_tx_{t,j}\mid\mathcal F_t]$. We claim
\[
|\bar g_{t,j}|\;\le\;C_g\bigl(|w_{t,j}|+|w^*_j|\bigr)+4KL^2d^{-1/2},
\qquad
C_g=C(1+K^3)L^2 .
\]
Removing the truncation changes $\bar g_{t,j}$ by at most
\[
K\,\E[h_t^2\mid\mathcal F_t]^{1/2}\,\Pr(\mathrm{trunc}\mid\mathcal F_t)^{1/2}\;\le\;4KL^2d^{-1/2},
\]
so it suffices to bound the untruncated mean. Condition on $\mathcal F_t$ and $x_{t,-j}$, write
\[
u_t=w_{t,j}x_{t,j}+S_j,
\qquad
v_t=w^*_jx_{t,j}+V_j,
\]
and set
\[
\psi(y)=\bigl(\sigma(S_j+w_{t,j}y)-\sigma(V_j+w^*_j y)\bigr)\,\sigma'(S_j+w_{t,j}y),
\]
so that $h_t=\psi(x_{t,j})$. Since $\E x_{t,j}=0$ and $\E x_{t,j}^2=1$, a second-order Taylor expansion with Lagrange remainder gives
\[
\E\bigl[x_{t,j}\,\psi(x_{t,j})\bigr]=\psi'(0)+\tfrac12\,\E\bigl[x_{t,j}^3\,\psi''(\zeta_j)\bigr],
\qquad |\zeta_j|\le|x_{t,j}|\le K .
\]
Direct computation using $\|\sigma^{(k)}\|_\infty\le L$ for $k\le3$ and $|\sigma(S_j)-\sigma(V_j)|\le L|S_j-V_j|$ gives
\[
|\psi'(0)|\le L^2|w_{t,j}|\bigl(1+|S_j-V_j|\bigr)+L^2|w^*_j|,
\qquad
|\psi''(\zeta_j)|\le CL^2\bigl(w_{t,j}^2+(w^*_j)^2\bigr)\bigl(1+K+|S_j-V_j|\bigr).
\]
Average over $x_{t,-j}$ using $\E|S_j-V_j|\le\|w_t-w^*\|\le2$ and $\E|x_{t,j}|^3\le K^3$, and use $w_{t,j}^2+(w^*_j)^2\le|w_{t,j}|+|w^*_j|$ on the sphere. The claim follows. The drift of coordinate $j$ is controlled by the size of coordinate $j$ itself, and the Gr\"onwall argument of Step 5 relies on this self-referential structure.

\paragraph{Step 4: martingale part.}
Let $M_{t,j}:=h_tx_{t,j}-\bar g_{t,j}$ and define the stopped martingale
\[
N_{t,j}:=\eta\sum_{s<t}\mathbf 1\{\tau_q>s\}\,q_s\,M_{s,j} .
\]
Its increments are bounded by $\bar b=4\eta e^{\Lambda}L^2K\vartheta$, with conditional variance at most $4\eta^2e^{2\Lambda}K^2L^4$. Freedman's inequality in maximal form, with a union bound over $j\in[d]$, gives with probability $\ge1-\delta/4$, simultaneously for all $j$ and all $t\le T$,
\[
|N_{t,j}|\;\le\;s^*:=C_N\,c\,e^{\Lambda}KL^2\sqrt{C_T}\;\sqrt{\frac{\log(16d/\delta)}{d}} ,
\]
after absorbing the lower-order $O(\vartheta\log(d/\delta)/d)$ term using $d\ge\mathrm{polylog}$.

\paragraph{Step 5: Gr\"onwall.}
Work on $E_{\mathrm{tr}}\cap E_q\cap E_N$, of probability $\ge1-\delta$. For $t\le T$, Step 1 gives
\[
|Y_{t,j}|\;\le\;|w_{0,j}|+\eta\sum_{s<t}q_s\,|\bar g_{s,j}|+|N_{t,j}| .
\]
Using $q_s\le e^{\Lambda}$, $|w_{s,j}|\le e^{\Lambda}|Y_{s,j}|$, and $\eta T=cC_T$, the drift sum is at most
\[
\eta\,C_g e^{2\Lambda}\sum_{s<t}|Y_{s,j}|
\;+\;cC_Te^{\Lambda}\Bigl(C_g|w^*_j|+4KL^2d^{-1/2}\Bigr).
\]
Discrete Gr\"onwall with rate $\lambda=cC_g e^{2\Lambda}$ gives $|Y_{t,j}|\le\Gamma_je^{\kappa C_T}$ for
\[
\Gamma_j=|w_{0,j}|+cC_Te^{\Lambda}\bigl(C_g|w^*_j|+4KL^2d^{-1/2}\bigr)+s^* ,
\]
hence
\[
|w_{t,j}|\;\le\;e^{\Lambda}|Y_{t,j}|\;\le\;e^{\Lambda+\lambda C_T}\,\Gamma_j
\;\le\;C^*\Bigl(|w_{0,j}|+|w^*_j|+\sqrt{\tfrac{\log(dT/\delta)}{d}}\Bigr),
\]
with $C^*=C^*(K,L,cC_T)$ independent of $d$, $T$, and $\delta$. \hfill$\qed$

\begin{remark}[Scope]
The proof uses only four facts, namely the product structure and boundedness of components, the bounds $\|\sigma^{(k)}\|_\infty\le L$ for $k=1,2,3$, the constraint $\|w_t\|=1$, and $\eta T=O(1)$. It uses neither the sign of the drift nor any property of the signal, and it assumes no spreadness of $w_t$. It applies verbatim to any projected iteration $w_{t+1}=\Pi_{\sph}(w_t-\eta\,h(u_t,v_t)x_t)$ with $|h(u,v)|\le L^2|u-v|$ and the corresponding derivative bounds. For sub-Gaussian components, the truncation extends to the events $\{\|x_t\|^2\le2K^2d\}$ and $\{|x_{t,j}|\le\vartheta\}$, the Taylor remainder is taken in integral form, and Freedman is replaced by a Bernstein-type inequality. Heavy-tailed components with finitely many moments are covered by \cref{prop:heavy}. For information exponent 2 the horizon satisfies $\eta T\asymp\log d$, and the Gr\"onwall factor degrades to $d^{O(c)}$, which still gives $\|w_t\|_4^2\le d^{O(c)}\sqrt{\log T/d}=o(1)$ for small $c$, but not the conjectured rate $\sqrt{\log T/d}$.
\end{remark}

\section{SGD Analysis and Proof of Theorem~\ref{thm:main}}
\label{app:sgd}

\paragraph{One-step expansion.}
The projected update gives
\[
\rho_{t+1}=\frac{\rho_t-\eta\,h_tv_t}{r_t},
\qquad
r_t^2=1-2\eta\,h_tu_t+\eta^2h_t^2\|x_t\|^2 .
\]
Expand $r_t^{-1}=1-\tfrac12z_t+O(z_t^2)$ and take conditional expectations. The first-order terms combine as
\[
-\eta\,\E\bigl[h_t\,(v_t-\rho_tu_t)\ \big|\ \mathcal F_t\bigr]
=-\eta\sqrt{1-\rho_t^2}\;\E\bigl[h_t\,\xi_t\ \big|\ \mathcal F_t\bigr]
=-\eta\sqrt{1-\rho_t^2}\;\Sg(w_t,w^*),
\]
since $v_t-\rho_tu_t=\sqrt{1-\rho_t^2}\,\xi_t$. In other words, projecting onto the tangent space amounts to inserting $\xi$ into the expectation. For the remainder, the dominant second-order term satisfies
\[
\eta^2\,\E\bigl[h_t^2\|x_t\|^2\ \big|\ \mathcal F_t\bigr]\le\frac{4c^2K^2L^4}{d},
\]
and all further terms are conditional moments of variables that are sub-exponential uniformly in $w_t$, carrying prefactors of order $c^2/d^2$ or smaller. Hence
\[
\E[\rho_{t+1}-\rho_t\mid\mathcal F_t]
=-\eta\sqrt{1-\rho_t^2}\,\Sg(w_t,w^*)+\Theta_t,
\qquad
|\Theta_t|\le C(K,L)\,c\cdot\eta .
\]
Throughout this section the step size is $\eta=c/d$ for a single constant $c$, taken below each of the finitely many thresholds that appear. The first is $c\le\alpha_{\min}/(4C(K,L))$, under which the drift is at least $\eta\alpha_{\min}/4$ wherever $\sqrt{1-\rho_t^2}\,|\Sg(w_t,w^*)|\ge\alpha_{\min}/2$.

\paragraph{Phase 1: escape.}
Let $T_1=\lceil8\rho_\star d/(c\alpha_{\min})\rceil$ with $\rho_\star:=2(1-\delta_\rho)$, and apply \cref{lem:deloc} with horizon $T_1$, for which $cC_T=8\rho_\star/\alpha_{\min}$ does not depend on $c$. Let $E_{\mathrm{del}}$ be its event, and keep the Step-0 truncation of \cref{app:deloc} in force, so that $|z_t|\le\tfrac12$ and the factor $r_t^{-1}$ is bounded throughout. On $E_{\mathrm{del}}$, \cref{lem:lindeberg} applies along the trajectory with $B$ replaced by $C(B+\sqrt{\log(dT_1/\delta)})$, so for $d\ge d_0\,\mathrm{polylog}$,
\[
\Sg(w_t,w^*)\le\SG(\rho_t)+o(1)\le-\tfrac12\alpha_{\min}
\qquad\text{whenever }\rho_t\in[-\tfrac12,1-\delta_\rho] .
\]
Stop the process at the first $t\le T_1$ at which the coordinate bound of \cref{lem:deloc} fails, which happens with probability at most $\delta$. The centered increments
\[
M_t=(\rho_{t+1}-\rho_t)-\E[\rho_{t+1}-\rho_t\mid\mathcal F_t]
\]
are conditionally sub-exponential with $\psi_1$-norm $b=C(K,L)\,\eta$, uniformly in $w_t$, since each constituent ($h_tv_t$, $h_tu_t$, $\eta h_t^2\|x_t\|^2$) is a product of conditionally sub-Gaussian variables. This holds because $|h_t|\le L^2|u_t-v_t|$, and boundedness of $\sigma$ is not used. Bernstein's inequality in maximal form, for martingales with conditionally sub-exponential increments, gives
\[
\Pr\Bigl[\max_{t\le T_1}\Bigl|\sum_{s<t}M_s\Bigr|\ge \tfrac14\Bigr]
\le 2\exp\Bigl(-\gamma\min\Bigl(\frac{1}{16\,T_1b^2},\ \frac{1}{4b}\Bigr)\Bigr)
=2e^{-\Omega(d)} ,
\]
using $T_1b^2=O(1/d)$ and $b=O(1/d)$. The drift is nonnegative while $\rho_t\in[-\tfrac12,1-\delta_\rho]$, and its sum over $[0,T_1]$ would be at least $2\rho_\star$ if $\rho_t$ stayed below $1-\delta_\rho$. On the event above, $\rho_t$ therefore never falls more than $\tfrac14$ below $\rho_0$, so it stays above $-\tfrac12$, and it reaches $1-\delta_\rho$ before $T_1$. Under uniform initialization $|\rho_0|\le\sqrt{2A\log d/d}$ with probability $1-2d^{-A}$ (the density of $\rho_0$ is $\propto(1-\rho^2)^{(d-3)/2}$), and the signal bound above covers the excursion range $\rho_t\in[-\tfrac12,1-\delta_\rho]$. The usual stopping argument shows that the hitting time $\tau:=\min\{t:\rho_t\ge1-\delta_\rho\}$ satisfies $\tau\le T_1$ with probability $\ge1-\delta-2e^{-\Omega(d)}$. Phase 2 starts at $\tau$. Let $E$ be the event that $|\rho_0|\le\sqrt{2A\log d/d}$, that the coordinate bound of \cref{lem:deloc} holds for all $t\le\tau$, that no truncation triggers at the steps $t<\tau$, and that $\tau\le T_1$. It is $\mathcal F_\tau$-measurable, and with $\delta=d^{-A}$ in \cref{lem:deloc} it has probability $1-O(d^{-A})$.

\paragraph{Phase 2: local strong convexity.}
At $w=w^*$ the Riemannian Hessian is
\[
z^\top\nabla^2_SL(w^*)\,z=\E\bigl[(\sigma'(v_t))^2\,(z^\top x)^2\bigr],
\qquad z\perp w^*,\ \|z\|=1 .
\]
Decompose $(z^\top x)^2$ into diagonal and off-diagonal parts.
\begin{itemize}
\item \emph{Diagonal.} Conditioning on $x_{-j}$ and Taylor-expanding $(\sigma'(w^*_jx_j+S^*_j))^2$ gives per-coordinate covariances of size $O(|w^*_j|\beta_3)$. Summing against $z_j^2$ contributes $O(\beta_3B/\sqrt d)$.
\item \emph{Off-diagonal.} For $j\ne k$ the leading term is constant in $(x_j,x_k)$ and vanishes by independence. The surviving terms are $c_{\rm od}\,w^*_jw^*_k+O\bigl(|w^*_jw^*_k|(|w^*_j|+|w^*_k|)\bigr)$, with $c_{\rm od}=\tfrac12\E[((\sigma')^2)''(v)]$ common to all pairs. The error sums against $z_jz_k$ to $O(B/\sqrt d)$, and
\[
\sum_{j\ne k}z_jz_k\,w^*_jw^*_k=(z\cdot w^*)^2-\sum_jz_j^2(w^*_j)^2=O(B^2/d),
\]
since $z\perp w^*$.
\end{itemize}
Berry--Esseen for the Lipschitz function $(\sigma')^2$ gives $\E[(\sigma'(v_t))^2]\ge\E[(\sigma'(g))^2]-O(\beta_3B/\sqrt d)$. Hence $\nabla_S^2\mathcal L(w^*)\succeq\mu I$ with $\mu\ge\E[(\sigma'(g))^2]-O(\beta_3B/\sqrt d)>0$ for $d$ large.

\paragraph{Phase 2: strong convexity near $w^*$.}
Write $\mathcal L(w)=\tfrac12\E[(\sigma(u)-\sigma(v))^2]$. On the sphere its Riemannian Hessian is
\[
\mathrm{Hess}\,\mathcal L(w)=P_w\nabla^2\mathcal L(w)P_w-\langle\nabla\mathcal L(w),w\rangle P_w,
\qquad P_w=I-ww^\top .
\]
Both terms are Lipschitz in $w$ with constant $C(L)(1+\beta_4)^{1/2}$, by $|\sigma(u)-\sigma(v)|\le L|u-v|$, $|\sigma'|,|\sigma''|\le L$, and $\E[(z^\top x)^4]\le3+\beta_4$ for unit $z$, and the curvature term vanishes at $w^*$. Hence, with $C_H,\beta_R=C(L)(1+\beta_4)^{1/2}$, we have $\|\mathrm{Hess}\,\mathcal L\|\le\beta_R$ everywhere and $\mathrm{Hess}\,\mathcal L\succeq\tfrac\mu2$ on
\[
\mathcal B:=\{w\in\sph:\rho\ge1-2\delta_\rho\},
\qquad
\delta_\rho\le\min\bigl(\tfrac14,\ \mu^2/(16C_H^2)\bigr).
\]
Integrating along the geodesic from $w^*$ to $w\in\mathcal B$, at angle $\theta=\arccos\rho$, gives
\begin{equation}
\label{eq:basin}
\Sg(w,w^*)\le-\tfrac\mu2\,\theta,
\qquad
\tfrac\mu4\|w-w^*\|^2\le \mathcal L(w)\le\tfrac{\beta_R}{2}\theta^2,
\qquad
\|\mathrm{grad}\,\mathcal L(w)\|^2\ge\frac{\mu^2}{2\beta_R}\,\mathcal L(w).
\end{equation}
The first bound holds because the unit tangent at $w$ pointing away from $w^*$ is $-a$, so $\Sg$ is minus the derivative of $\mathcal L$ along the geodesic. None of this uses delocalization of $w$.

\paragraph{Phase 2: the iterate stays in the basin.}
Phase 1 stops at $\rho\ge1-\delta_\rho$, while \eqref{eq:basin} holds down to $1-2\delta_\rho$. On the band between the two, $\theta_t\ge\sqrt{2\delta_\rho}$ and $\sin\theta_t\ge\tfrac2\pi\theta_t$, so the one-step expansion gives
\[
\E[\rho_{t+1}-\rho_t\mid\mathcal F_t]\;\ge\;\eta\Bigl(\frac\mu\pi\,\theta_t^2-C(K,L)\,c\Bigr)\;\ge\;\eta\,\frac{\mu\delta_\rho}{\pi}=:\eta\,\bar a
\qquad\text{for } c\le\frac{\mu\delta_\rho}{\pi C(K,L)} .
\]
The drift therefore points into the basin across the whole band. To leave $\mathcal B$, the walk must cross the band downward against this drift. Over $m$ steps this requires the centered increments, whose $\psi_1$-norm is $b=O(\eta)$, to sum to at most $-(\tfrac34\delta_\rho+m\eta\bar a)$. Bernstein's inequality and $(x+y)^2\ge4xy$ bound the probability by
\[
\exp\Bigl(-\gamma\min\Bigl(\frac{3\delta_\rho\,\eta\bar a}{b^2},\ \frac{\delta_\rho}{b}\Bigr)\Bigr)=e^{-\Omega(d)} .
\]
A union bound over the $O(T^2)$ start times and lengths, with the Step-0 truncation kept in force over the whole horizon $T=T_1+T_2$ and the usual stopping-time bookkeeping, shows that the iterate leaves $\mathcal B$ before time $T$ with probability $e^{-\Omega(d)}$.

\paragraph{Phase 2: contraction.}
Since $w_t-\eta g_t=(1-\eta h_tu_t)\bigl(w_t-\eta'_tP_{w_t}g_t\bigr)$ with $\eta'_t=\eta\bigl(1+O(\eta|h_tu_t|)\bigr)$, each update is a retraction step $w_{t+1}=R_{w_t}(-\eta'_tP_{w_t}g_t)$, where $R_w(\xi)=(w+\xi)/\|w+\xi\|$. Because $\|R_w(\xi)-(w+\xi)\|\le\|\xi\|^2$, the usual descent inequality
\[
\mathcal L(R_w(\xi))\le \mathcal L(w)+\langle\mathrm{grad}\,\mathcal L(w),\xi\rangle+\beta\|\xi\|^2
\]
holds with $\beta=C(L)(1+\beta_4)^{1/2}$. The stochastic gradient satisfies the strong-growth bound
\[
\E\bigl[\|P_{w_t}g_t\|^2\ \big|\ \mathcal F_t\bigr]\;\le\;C_\sigma\,d\,\mathcal L(w_t),
\qquad
C_\sigma=2K^2\,\|\sigma'\|_\infty^2 ,
\]
from $\|x_t\|^2\le K^2d$. Combining these with the gradient bound in \eqref{eq:basin}, as in the strong-growth analysis of \citet{vaswani2019fast}, gives on $\mathcal B$
\[
\E[\mathcal L(w_{t+1})\mid\mathcal F_t]\;\le\;\Bigl(1-\frac{c\,\mu^2}{8\beta_Rd}\Bigr)\mathcal L(w_t)
\qquad\text{for } c\le\frac{\mu^2}{16\beta\beta_RC_\sigma},
\]
up to lower-order corrections from the truncation.

\paragraph{Assembly.}
Let $q=c\mu^2/(8\beta_Rd)$ and $\kappa:=8\beta_R/(c\mu^2)$, a condition number for this phase. Run $T=T_1+T_2$ steps with $T_2=O(\kappa\,d\log(1/\varepsilon))$. Since $\tau\le T_1$ on $E$ and $\mathcal L(w_\tau)\le\tfrac{\beta_R}{2}\theta_\tau^2\le3\beta_R$, the contraction gives
\[
\E\bigl[\mathcal L(w_T)\,\mathbf 1\{w_t\in\mathcal B\ \text{for all } t\le T\}\ \big|\ \mathcal F_\tau\bigr]\;\le\;e^{-qT_2}\,3\beta_R\;\le\;\frac{\mu\varepsilon}{8}.
\]
Quadratic growth turns this into a bound on $\|w_T-w^*\|^2$. Leaving $\mathcal B$ or a failure of the truncation costs at most $4(e^{-\Omega(d)}+\varepsilon/16)$, since $\|w_T-w^*\|^2\le4$. Hence $\E[\|w_T-w^*\|^2\mid\mathcal F_\tau]\le\varepsilon$ on $E$ for $d\ge d_0\,\mathrm{polylog}(d/\varepsilon)$. With $\Pr(E)\ge1-O(d^{-A})$ from Phase 1, this proves \cref{thm:main}. \hfill$\qed$

\section{Symmetric and Small-Skewness Targets: Proofs of Theorems~\ref{thm:symmetric} and~\ref{thm:skew}}
\label{app:symmetric}

\paragraph{Signal decomposition (\cref{eq:decomp} of the main text).}
Let $H(u,v)=(\sigma(u)-\sigma(v))\sigma'(u)$, so $\partial_vH=-\sigma'(u)\sigma'(v)$. Write $(u^{(j,z)},v^{(j,z)})$ for $(u,v)$ with $x_j$ replaced by its zero-bias version. Step 1 of \cref{app:zerobias}, applied to $g(\tau)=H(S_j+w_j\tau,\,V_j+w^*_j\tau)$, gives
\[
\E[x_j\,H(u,v)]=\E\Bigl[\bigl(w_j\,\partial_uH+w^*_j\,\partial_vH\bigr)\bigl(u^{(j,z)},v^{(j,z)}\bigr)\Bigr].
\]
Multiply by $a_j$, sum over $j$, and insert the unreplaced expectations:
\[
\Sg(w,w^*)
=(a\cdot w)\,\E[\partial_uH]+(a\cdot w^*)\,\E[\partial_vH]+E
=-\sqrt{1-\rho^2}\;\E[\sigma'(u)\sigma'(v)]\;+\;E ,
\]
with
\[
E=\sum_ja_j\bigl(w_j\Delta_j^u+w^*_j\Delta_j^v\bigr),
\qquad
\Delta_j^\bullet:=\E\bigl[\partial_\bullet H(u^{(j,z)},v^{(j,z)})\bigr]-\E\bigl[\partial_\bullet H(u,v)\bigr].
\]
Taylor expansion as in \cref{app:zerobias} gives, for symmetric components (where $\E X_j^z=\kappa_3^{(j)}/2=0$),
\[
|\Delta_j^\bullet|\;\le\;C(K,L)\,\bigl(w_j^2+(w^*_j)^2\bigr).
\]
Here some care is needed, because the derivatives $D^\alpha H$ with $2\le|\alpha|\le3$ are \emph{not} uniformly bounded (\cref{rem:admiss}). The mixed and pure-$v$ derivatives are bounded by $L^2$, but the pure-$u$ derivatives contain $(\sigma(u)-\sigma(v))\sigma'''(u)$ and $(\sigma(u)-\sigma(v))\sigma''''(u)$, which \cref{ass:act}(ii) controls only up to a factor $C(L,|\sigma(0)|)(1+|v|)$. Since the zero-bias variable satisfies $|X_j^z|\le K$ (\cref{lem:zb}), the Taylor remainder in the coordinate $x_j$ is bounded pointwise by $C(K,L)(w_j^2+(w^*_j)^2)(1+|V_j|)$, and taking the expectation over $V_j$ ($\E[1+|V_j|]\le2$) yields the display.

\paragraph{Proof of Theorem~\ref{thm:symmetric}.}
By \cref{lem:deloc}, along Phase 1,
\[
|w_{t,j}|\le C\bigl(|w^*_j|+\epsilon_d\bigr),
\qquad
\epsilon_d=\sqrt{\log(dT/\delta)/d},
\qquad
|a_j|\le\frac{|w^*_j|+|w_{t,j}|}{\sqrt{1-\rho^2}} .
\]
Split the sum defining $E$ into off-support and on-support parts:
\[
|E|\;\le\;
\underbrace{C(K,L)\;\mathrm{polylog}\cdot d^{-1/2}}_{j\notin\mathrm{supp}(w^*)}
\;+\;
\underbrace{\frac{C(K,L)}{\sqrt{1-\rho^2}}\sum_j(w^*_j)^4}_{j\in\mathrm{supp}(w^*)}
\;\le\;
C'\Bigl(\mathrm{polylog}\cdot d^{-1/2}+\frac{\|w^*\|_4^4}{\sqrt{1-\rho^2}}\Bigr).
\]
Under $\|w^*\|_4^4\le c_0:=\tfrac12(1-\rho_{\max}^2)\,m_\sigma/C'$ and $d\ge\mathrm{polylog}$, the decomposition gives
\[
\Sg(w_t,w^*)\;\le\;-\tfrac12\sqrt{1-\rho_t^2}\;m_\sigma\;<\;0
\qquad\text{on }\rho_t\le1-\delta_\rho .
\]
Here $m_\sigma>0$ by \cref{ass:act}(iii), and for pointwise-monotone $\sigma$ it is automatic by \cref{lem:msigma} of the main text. No assumption on $c_1^*$ is needed, by \cref{lem:c1}. Phases 1--2 then proceed as in \cref{app:sgd}, and the Hessian bound at $w^*$ holds with the same on-support/off-support split, giving
\[
\mu\;\ge\;\E[(\sigma'(g))^2]-O(\|w^*\|_4^2)-O(\mathrm{polylog}/\sqrt d).
\]
\hfill$\qed$

\paragraph{Proof of \cref{lem:c1}.}
Componentwise zero-bias with $g=\sigma$ gives $\E[x_j\sigma(v)]=w^*_j\,\E[\sigma'(v^{(j,z)})]$. Multiply by $w^*_j$ and sum:
\[
c_1^*=\E[v\,\sigma(v)]=\sum_j(w^*_j)^2\;\E\bigl[\sigma'(v^{(j,z)})\bigr].
\]
Each term is positive when $\sigma'>0$. Quantitatively,
\[
\E[(v^{(j,z)})^2]=1-(w^*_j)^2+(w^*_j)^2\,\E[(X_j^z)^2]\le1+\beta_4/3 .
\]
The mean $\E v^{(j,z)}=w^*_j\kappa_3^{(j)}/2$ need not vanish, so we use the second moment rather than the variance. Markov's inequality applied to $(v^{(j,z)})^2$ gives $\Pr(|v^{(j,z)}|\le R)\ge\tfrac12$ for $R^2=2(1+\beta_4/3)$, whence $\E[\sigma'(v^{(j,z)})]\ge\tfrac12\min_{[-R,R]}\sigma'$. Summing against $(w^*_j)^2$ completes the proof. \hfill$\qed$
\begin{remark}[Activations without pointwise monotonicity]
\label{rem:geluc1}
\cref{lem:c1} requires $\sigma'>0$ pointwise and does not cover GELU or SiLU. For GELU, positivity nonetheless holds under every symmetric law. For any symmetric unit-variance projection $v$, in every dimension,
\[
c_1^*=\E[v\,\mathrm{GELU}(v)]=\E[v^2\Phi(v)]=\tfrac12\,\E\bigl[v^2\bigl(\Phi(v)+\Phi(-v)\bigr)\bigr]=\tfrac12 .
\] This covers the symmetric laws of \cref{app:experiments}. For the centered-exponential law there we measure $c_1^*=0.456,\,0.489,\,0.499$ at $d=10,10^2,10^3$.
\end{remark}

\paragraph{Proof of Theorem~\ref{thm:skew}.}
For asymmetric components, the leading term of $E$ is
\[
\frac12\sum_j\kappa_3^{(j)}\,a_j\,\E\Bigl[w_j^2\,\partial_u^2H+2w_jw^*_j\,\partial_u\partial_vH+(w^*_j)^2\,\partial_v^2H\Bigr],
\]
the first Taylor coefficient of the zero-bias difference in the coordinate $x_j$, which perturbs $u$ and $v$ simultaneously along the direction $(w_j,w^*_j)$. No relation between $w_j$ and $\rho w^*_j$ is assumed. Let $S^*=\mathrm{supp}(w^*)$, $|S^*|\le k$. For $j\notin S^*$, \cref{lem:deloc} gives $|w_{t,j}|\le C\epsilon_d$, so this part contributes $O(\beta_3\,\mathrm{polylog}/\sqrt d)$ as in \cref{thm:symmetric}. For $j\in S^*$ the argument satisfies $|v|\le K\|w^*\|_1\le K\sqrt k$, and the range is preserved under the zero-bias replacement since $|X_j^z|\le K$ (\cref{lem:zb}). Hence each second derivative is bounded by $\Lambda_\sigma(K\sqrt k)$ and the bracket by $2(w_j^2+(w^*_j)^2)\Lambda_\sigma(K\sqrt k)$. With $|a_j|\le(|w^*_j|+|w_{t,j}|)/\sqrt{1-\rho^2}$ and $|w_{t,j}|\le C(|w^*_j|+\epsilon_d)$ from \cref{lem:deloc},
\[
\Bigl|\frac12\sum_{j\in S^*}\cdots\Bigr|
\;\le\;\frac{C\,\max_{i\in S^*}|\kappa_3^{(i)}|\,\Lambda_\sigma(K\sqrt k)}{\sqrt{1-\rho^2}}\bigl(\|w^*\|_3^3+\epsilon_d\bigr)
\;\le\;\frac{C\,\max_{i\in S^*}|\kappa_3^{(i)}|\,\Lambda_\sigma(K\sqrt k)}{\sqrt{1-\rho^2}} ,
\]
using $\|w^*\|_3^3\le\|w^*\|_2^3=1$. Since $1-\rho^2\ge\delta_\rho$ on $\rho\le1-\delta_\rho$, the condition $\max_i|\kappa_3^{(i)}|\Lambda_\sigma(K\sqrt k)\le\delta_\rho m_\sigma/C_{\mathrm{sk}}$ with $C_{\mathrm{sk}}:=4C$ keeps this below
\[
\frac{\delta_\rho\,m_\sigma}{4\sqrt{1-\rho^2}}\;\le\;\frac{(1-\rho^2)\,m_\sigma}{4\sqrt{1-\rho^2}}\;=\;\tfrac14\sqrt{1-\rho^2}\;m_\sigma ,
\]
half the margin used in \cref{thm:symmetric}. The unbounded pure-$u$ derivatives are controlled on $\{|v|\le K\sqrt k\}$ by $\Lambda_\sigma(R)\le C(L,|\sigma(0)|)(1+R)$, recorded before \cref{thm:skew}, and the fourth-order part is handled by $\|w^*\|_4^4\le c_0$ as above. Under these conditions the conclusion of Theorem~\ref{thm:main} holds for $w^*$. \hfill$\qed$

\section{Counterexamples: Proofs of Propositions~\ref{prop:pairwise} and~\ref{prop:traj}}\label{app:counter}

\paragraph{Proof of Proposition~\ref{prop:pairwise}.}
For regularity, $\sigma'(t)=\gamma_0+\beta^{-1}\varphi(\tfrac{t-c-s}{\beta})>0$ with $\gamma_0=0.05$, $\beta=0.3$, and all higher derivatives are polynomials times $\varphi$, so \cref{ass:act} holds. The law of $(u,v,\xi)$ is supported on four atoms of probability $\tfrac14$ each. With $m:=c+s$,
\[
(u,v)\in\bigl\{(m,\ c-s),\ (c-s,\ -m),\ (s-c,\ m),\ (-m,\ s-c)\bigr\},
\qquad \xi=v .
\]
Therefore
\[
\Sg(w,w^*)=\frac14\sum_{\mathrm{atoms}}\bigl(\sigma(u)-\sigma(v)\bigr)\,\sigma'(u)\,v ,
\]
a finite sum of values of $\Phi$ and $\varphi$ at explicit points. Evaluation with $c=\cos\tfrac\pi6$, $s=\sin\tfrac\pi6$ gives
\[
\Sg(w,w^*)=+0.05796\ldots
\]
The dominant contribution is the atom $(u,v)=(m,\,c-s)$:
\[
\frac14\bigl(\sigma(m)-\sigma(c-s)\bigr)\,\sigma'(m)\,(c-s)
\;\approx\;\frac14\cdot\frac{\gamma}{2}\cdot\frac{\varphi(0)}{\beta}\,(c-s)\;\approx\;0.06 ,
\]
the configuration $0<v<u$, in which $u=m$ sits under the bump of $\sigma'$ and the positive difference $\sigma(u)-\sigma(v)$ is multiplied by $\xi>0$. It evaluates to $+0.0694$. The three remaining atoms total $-0.0114$. The largest, $(u,v)=(s{-}c,\,m)$, contributes $-0.0100$ and is damped by $\sigma'(s{-}c)\approx\gamma_0$ (its bump factor $\beta^{-1}\varphi(2s/\beta)$ is negligible), and the other two are smaller still. Since the four-atom sum is finite arithmetic, the positivity is verifiable by hand or by interval arithmetic. The same construction with uniform components on $[-\sqrt3,\sqrt3]$, $\gamma_0=0.02$, $\beta=0.15$, gives $\Sg=+0.0018$ by Gauss--Legendre quadrature. \hfill$\qed$
\paragraph{In-plane flow.}
Restricting the population flow to the plane $\mathrm{span}(w,w^*)$ and parametrizing $w(\vartheta)=(\cos\vartheta,\sin\vartheta)$, the circle flow $\dot\vartheta=-\partial_\vartheta L$ has eight equilibria. The exhibited pair lies on the branch between the repellers at $\rho=-0.966$ and $\rho=+0.222$, on which $\rho$ is monotone in $\vartheta$, so $\dot\rho$ is a well-defined function of $\rho$ there. The branch contains a stable zero at $\rho\approx-0.451$ whose basin is the whole branch, i.e.\ $\{\rho<0.222\}$ in the branch parametrization. On the complementary arcs the flow converges to other equilibria (including one at $\rho\approx+0.877$), so the statement is branch-wise, not a statement about $\rho$ alone. Indeed, $\dot\rho$ is not a function of $\rho$ globally, and already at $\rho=0$ the two branches carry opposite signs.

\paragraph{Proof of Proposition~\ref{prop:traj}.}
Here $v\in\{\pm1\}$ and
\[
\Sg_{\rm geo}(\rho)=\frac12\sum_{v=\pm1}\int\bigl(\sigma(u)-\sigma(v)\bigr)\,\sigma'(u)\,\bigl(\sqrt{1-\rho^2}\,v-\rho g\bigr)\,\varphi(g)\,dg,
\qquad u=\rho v+\sqrt{1-\rho^2}\,g :
\]
a one-dimensional Gaussian integral of an explicit smooth function. The hypotheses and part (i) are verified by interval arithmetic, and part (ii) combines delocalization, a conditional CLT, and the certified band bound. Throughout, $L:=\max_{k\le4}\|\sigma^{(k)}\|_\infty$ ($\approx8.8\times10^4$ for this activation, dominated by $\|\sigma''''\|_\infty$, which \cref{lem:sparsegeo} genuinely uses). Constants depending on $L$ are not optimized.

\emph{Hypotheses.} $c_1^*=\tfrac12(\sigma(1)-\sigma(-1))=\gamma_0=0.005>0$, since both $\pm1$ lie on the flat part of the bump (the $\Phi$-terms differ from $\{0,1\}$ by less than $\Phi(-4.9)$). The certified enclosure is $c_1^*=0.005000143\pm10^{-15}$.

\textbf{Part (i): positivity.} The band claim is proved by ball arithmetic with certified quadrature in Arb \citep{johansson2017arb,johansson2019numerical}. $[0.30,0.76]$ is covered by $359$ adaptively bisected subintervals. On each, $\rho$ enters as a ball containing the whole subinterval, so one enclosure bounds $\Sg_{\rm geo}$ simultaneously for every $\rho$ there. Every enclosure is strictly positive, and the minimum certified lower bound is $6.2\times10^{-6}$. The Gaussian tail $|g|>10$ is bounded in closed form below $10^{-20}$, uniformly in $\rho$, and all activation constants are rationals. Certified enclosures give the stated values, $\Sg_{\rm geo}(0.64)=0.0078175234773761\pm10^{-16}$, $\Sg_{\rm geo}(0.30)=5.238572\times10^{-4}\pm10^{-16}$, and $\Sg_{\rm geo}(0.76)=1.424668\times10^{-3}\pm10^{-16}$. The same certificate yields the uniform bound $\Sg_{\rm geo}\ge\alpha_0:=5\times10^{-4}$ on $[1/3,\,0.76]$ ($323$ subintervals), used in part (ii). For orientation, the positive window extends slightly beyond the certified band. Dense-grid evaluation (trapezoid on $[-9,9]$, step $8\times10^{-4}$) locates the sign changes near $\rho=0.257$ and $\rho=0.770$, and Monte Carlo with $2\times10^7$ samples independently gives $+0.00793\pm0.00008$ at $\rho=0.64$.

\textbf{Part (ii): expulsion.} The proof combines three ingredients. Delocalization holds for any target. A one-dimensional comparison, conditional on $x_1$, reduces the signal for the sparse target to the geodesic profile. The certified bound on the band then becomes a drift barrier. We first record the comparison.

\begin{lemma}[Geodesic comparison for sparse targets]
\label{lem:sparsegeo}
Let \cref{ass:input} hold, $w^*=e_1$, and let $\sigma$ satisfy $\max_{1\le k\le4}\|\sigma^{(k)}\|_\infty\le L$ and $|\sigma(t)|\le L(1+|t|)$. Write $w=\rho e_1+w_\perp$ with $w_\perp$ supported on coordinates $\{2,\dots,d\}$, $\|w_\perp\|=\sqrt{1-\rho^2}$, and $\sqrt d\,\|w_\perp\|_\infty\le B$. Then for every $\rho\in[0,4/5]$,
\[
\bigl|\Sg(w,e_1)-\Sg_{\rm geo}(\rho)\bigr|\;\le\;C(L)\,(1+\beta_5)\,\frac{B}{\sqrt d}\Bigl(1+\frac{B^2}{d}\Bigr).
\]
\end{lemma}

\begin{proof}
Under the product law, $v=x_1$ is independent of $x_{-1}$, hence of $Y:=w_\perp^\top x$. Set $s=\sqrt{1-\rho^2}$. Then $u=\rho v+Y$, and $a=(e_1-\rho w)/s=s\,e_1-(\rho/s)w_\perp$ gives $\xi=sv-(\rho/s)Y$. Therefore
\[
\Sg(w,e_1)=\E\bigl[F_{v,\rho}(Y)\bigr],
\qquad
F_{v,\rho}(y):=\bigl(\sigma(\rho v+y)-\sigma(v)\bigr)\,\sigma'(\rho v+y)\,\bigl(sv-(\rho/s)y\bigr),
\]
while $\Sg_{\rm geo}(\rho)=\E[F_{v,\rho}(sg)]$, $g\sim N(0,1)$. Condition on $v\in\{\pm1\}$ and exchange the coordinates of $Y$ against Gaussians one at a time, as in the proof of \cref{lem:wl} with one variable in place of two. The influence of coordinate $k\ge2$ is $w_k^2$, with $\sum_{k\ge2}w_k^2=s^2$ and $\max_kw_k^2\le B^2/d$. On $[0,4/5]$ one has $\rho/s\le4/3$, and $\sigma$ has bounded derivatives up to fourth order with linear growth. The fourth derivative is genuinely used, since $\partial_y^3F_{v,\rho}$ contains the term $(\sigma(\rho v+y)-\sigma(v))\,\sigma''''(\rho v+y)\,(sv-(\rho/s)y)$, and $|v|=1$ keeps every such term of at most quadratic growth in $y$. Hence $F_{v,\rho}$ lies in the weighted class of \cref{lem:frho}, with norm $C(L)$ uniform over $\rho\le4/5$, and the third-order Lindeberg remainder is bounded as in \cref{lem:wl}.
\end{proof}

With the lemma in hand, run SGD for $T=C_Td$ steps, fix $B$ with $\sqrt d\max_{j\ge2}|w_{0,j}|\le B$ (this is the hypothesis of part (ii) that the part of $w_0$ off the support of $w^*$ is incoherent), and recall the certified bound $\Sg_{\rm geo}\ge\alpha_0=5\times10^{-4}$ on $[1/3,\,0.76]$ from part (i). All constants below depend only on $(\sigma,C_T,B)$.

\textbf{Step 1: incoherence.} \Cref{lem:deloc} applies verbatim, since its proof uses neither the sign of the drift nor any property of the signal (see the remark on scope in \cref{app:deloc}), and the derivative bounds it needs are contained in the $L$ above. On an event of probability $1-\delta$, $\sqrt d\,|w_{t,j}|\le C(B+\sqrt{\log(dT/\delta)})=:B_T$ simultaneously for all $j\ge2$ and $t\le T$.

\textbf{Step 2: signal along the trajectory.} On that event, whenever $\rho_t\in[1/3,0.76]$, \cref{lem:sparsegeo} gives, for $d\ge d_0\,\mathrm{polylog}$,
\[
\Sg(w_t,e_1)\;\ge\;\Sg_{\rm geo}(\rho_t)-C(L)B_T/\sqrt d\;\ge\;\tfrac34\alpha_0 .
\]

\textbf{Step 3: drift.} The one-step expansion of \cref{app:sgd} uses neither the input law nor the sign of the signal, and it gives
\[
\E[\rho_{t+1}-\rho_t\mid\mathcal F_t]=-\eta\sqrt{1-\rho_t^2}\,\Sg(w_t,e_1)+\Theta_t,
\qquad |\Theta_t|\le C(L)\,c\,\eta .
\] Since $\sqrt{1-\rho_t^2}\ge0.64$ on $[1/3,0.76]$, taking $c_0=0.64\,\alpha_0/(4C(L))$ makes the conditional drift at most $-\eta\alpha$, $\alpha:=\alpha_0/4$, whenever $\rho_t\in[1/3,0.76]$.

\textbf{Step 4: no ascent.} The centered increments $M_t$ are conditionally sub-exponential with $\psi_1$-norm $b=C(L)\eta$, as in \cref{app:sgd}. To exceed $0.76$ the trajectory must cross $[0.70,0.76]$ upward while the drift there is at most $-\eta\alpha$, so an up-crossing requires $\sum M_t\ge0.06$ over some window in $[0,T]$. Bernstein's inequality in maximal form for conditionally sub-exponential martingale increments (the window ends at a random exit time) bounds each window's probability by $2\exp(-\gamma\min(0.06^2/(Tb^2),\,0.06/b))=e^{-\Omega(d)}$, using $Tb^2=O(1/d)$ and $b=O(1/d)$. A union bound over the at most $T$ entry times leaves $e^{-\Omega(d)}$. Hence $\rho_t\le0.76$ throughout, and the same argument applied to the band $[0.34,0.40]\subset[1/3,0.76]$ shows that once the trajectory has passed below $1/3$, it does not climb back above $0.40$.

\textbf{Step 5: descent.} While $\rho_t\in[1/3,0.70]$, the cumulative drift over $T_2:=\lceil Cd/(c\alpha_0)\rceil$ steps is at most $-2(7/10-1/3)$, and $\Pr[|\sum_{t<T_2}M_t|\ge\tfrac13]\le2e^{-\Omega(d)}$ by the same Bernstein bound. The usual stopping argument (Phase 1 of \cref{app:sgd} with the drift sign reversed) yields $\rho_t\le1/3$ for some $t\le T_2$, hence $\rho_t\le0.40$ for all $t\in[T_2,T]$ by Step~4. This proves part (ii) and completes the proof of \cref{prop:traj}. \hfill$\qed$

\paragraph{Numerical illustration.}

The expulsion is already visible at moderate dimension. At $d=512$, $\eta=2/d$, $2.5\times10^5$ steps, three seeds, and initialization $w_0=\tfrac12e_1+\tfrac{\sqrt3}2w_\perp$ with $w_\perp$ uniform on the sphere orthogonal to $e_1$, all runs return to $|\rho_t|\le0.1$. Softplus from the same initialization ($\eta=0.5/d$) exceeds $\rho=0.99$ within $10^4$ steps (first crossings at steps $8192$, $8509$, $8493$). \Cref{fig:breakdown} shows the same behavior at $d=256$. The runs illustrate the population mechanism at accessible dimensions. The constants of part~(ii) are not optimized, and the certified threshold $d_0$ lies far above these values.

\begin{lemma}[Endpoints]
\label{lem:endpoints}
Let \cref{ass:input,ass:act} hold with $\sigma'>0$, and let $v$ be any unit-variance projection. Then (i) $\Sg_{\rm geo}(0)=-\E[\sigma'(g)]\,c_1^*<0$, and (ii) there is $c_1(\sigma,K)>0$ such that $\Sg_{\rm geo}(\rho)<0$ for all $\rho\in[1-c_1,1)$.
\end{lemma}

\paragraph{Proof of \cref{lem:endpoints}.}
(i) At $\rho=0$, $u=g$ is independent of $v$, and $\xi=v$, so
\[
\Sg_{\rm geo}(0)=\E[\sigma(g)\sigma'(g)]\,\E[v]-\E[\sigma'(g)]\,\E[v\sigma(v)]=-\E[\sigma'(g)]\,c_1^* ,
\]
which is negative by \cref{lem:c1}.

(ii) Since $v-\rho u=\sqrt{1-\rho^2}\,\xi$ and $v-\rho u=(v-u)+(1-\rho)u$,
\[
\sqrt{1-\rho^2}\;\Sg_{\rm geo}(\rho)=-G+(1-\rho)D,
\qquad
G:=\E\bigl[(\sigma(u)-\sigma(v))\,\sigma'(u)\,(u-v)\bigr],
\qquad
D:=\E\bigl[(\sigma(u)-\sigma(v))\,\sigma'(u)\,u\bigr].
\]
The integrand of $G$ is pointwise nonnegative, since $(\sigma(u)-\sigma(v))(u-v)\ge0$ by monotonicity and $\sigma'>0$. Along the geodesic, $\E[(u-v)^2]=2(1-\rho)$. Choose $R=R(K)$ so that the event $\{|u|\vee|v|\le R\}$ carries at least half of $\E[(u-v)^2]$ (Cauchy--Schwarz and fourth moments). Then
\[
G\;\ge\;\Bigl(\min_{[-R,R]}\sigma'\Bigr)^2\,(1-\rho)\;=:\;\kappa_R^2\,(1-\rho) .
\]
For $D$, Cauchy--Schwarz gives $|D|\le L^2\,\E[|u-v|\,|u|]\le L^2\sqrt{2(1-\rho)}$. Hence
\[
\sqrt{1-\rho^2}\;\Sg_{\rm geo}(\rho)\;\le\;-(1-\rho)\Bigl(\kappa_R^2-L^2\sqrt{2(1-\rho)}\Bigr)\;<\;0
\qquad\text{for }1-\rho<\frac{\kappa_R^4}{2L^4} .
\]
\hfill$\qed$

\section{Convex Activations: Tail Curvature and Proof of Theorem~\ref{thm:convex}}
\label{app:convex}

Throughout this section $v$ is Rademacher ($w^*=e_1$), $g\sim N(0,1)$ is independent, $s=\sqrt{1-\rho^2}$, $u=\rho v+sg$, $\xi=sv-\rho g=(v-\rho u)/s$, and $\Sg_{\rm geo}$ is the geodesic signal of \cref{eq:geo}. We write $f$ for the density of $N(\rho,s^2)$ and $Q:=1-\Phi$. The activation is nondecreasing and convex with $\sigma(1)>\sigma(-1)$ and $L_1:=\sup\sigma'<\infty$, so that
\begin{equation}
\label{eq:sigrep}
\sigma'(t)=a+\nu\bigl((-\infty,t]\bigr),
\qquad a=\inf\sigma'\ge0,\qquad \nu\ \text{a finite nonnegative Borel measure},\ \nu(\R)=L_1-a .
\end{equation}
The endpoint $\rho=0$ of \cref{thm:convex} follows from the identity in the proof of \cref{lem:endpoints}(i), which uses only the independence of $g$ and $v$. It gives $\Sg_{\rm geo}(0)=-\E[\sigma'(g)]\,c_1^*<0$, since $c_1^*=\tfrac12(\sigma(1)-\sigma(-1))>0$ and $\E[\sigma'(g)]>0$ for a nonconstant convex $\sigma$. Except where stated, $\rho\in(0,1)$ is fixed.

We first prove \cref{prop:tailconvex}, the case of curvature at or beyond $\sqrt3$. It is subsumed by \cref{thm:convex}, but its pointwise mechanism is sharp at $\sqrt3$ (remark below) and its proof is independent of the machinery that follows. The proof of the theorem occupies the remainder of the section.

\subsection{Tail curvature: atom domination.}

\begin{proposition}[Tail-convex activations cannot reverse the signal]
\label{prop:tailconvex}
Let $\sigma$ be nondecreasing and convex with
\[
\sigma'(t)=a+\nu\bigl((-\infty,t]\bigr),
\qquad a>0,\qquad \nu\ \text{a finite measure with}\ \operatorname{supp}\nu\subset[\sqrt3,\infty),
\]
i.e.\ $\sigma$ carries all of its curvature at or beyond $\sqrt3$, in an arbitrary profile. Then
\[
\Sg_{\rm geo}(\rho)\;\le\;-a^2\sqrt{1-\rho^2}\;<\;0
\qquad\text{for every }\rho\in[0,1).
\]
Moreover, for the single ramp $\sigma(t)=(t-\theta)_+$ with any $\theta\ge1$, $\Sg_{\rm geo}(\rho)<0$ for every $\rho\in(0,1)$. At $\rho=0$ the signal vanishes, $\Sg_{\rm geo}(0)=-\E[\sigma'(g)]\,c_1^*=0$, since $c_1^*=\tfrac12(1-\theta)_+=0$.
\end{proposition}

\begin{lemma}[Atom-domination kernel]
\label{lem:kernel}
Fix $\rho\in(0,1)$ and let $f_\pm(u):=\varphi\bigl(\tfrac{u\mp\rho}{s}\bigr)$. For every $u\ge\sqrt3$,
\[
(1-\rho u)\,f_+(u)\;\le\;(1+\rho u)\,f_-(u),
\]
with strict inequality. Consequently, for every $\theta\ge\sqrt3$ and every measurable weight $W:(\theta,\infty)\times\{\pm1\}\to[0,\infty)$ with $W(u,-1)\ge W(u,+1)$,
\[
\E\bigl[W(u,v)\,\mathbf 1\{u>\theta\}\,\xi\bigr]\;\le\;0 .
\]
\end{lemma}

\begin{proof}
If $\rho u\ge1$ the pointwise inequality is trivial, since the left side is nonpositive. For $\rho u<1$ both sides are positive, and taking logarithms and using $\tfrac{(u+\rho)^2-(u-\rho)^2}{2s^2}=\tfrac{2\rho u}{1-\rho^2}$, it is equivalent to
\[
\operatorname{artanh}(\rho u)\;\ge\;\frac{\rho u}{1-\rho^2}.
\]
Expand both sides with $z=\rho u$, using $\operatorname{artanh}(z)=\sum_{k\ge0}\frac{z^{2k+1}}{2k+1}$ and $\frac{z}{1-\rho^2}=\sum_{k\ge0}z\rho^{2k}$. The $k$-th terms compare as $\frac{z^{2k+1}}{2k+1}\ge z\rho^{2k}\iff u^{2k}\ge2k+1$, which holds for all $k\ge1$ when $u\ge\sqrt3$, since $u^{2k}\ge3^k\ge2k+1$, and the terms $k\ge2$ are strict. For the consequence, condition on $v$. The law of $u$ given $v=\pm1$ has density $f_\pm/s$ and $\xi=(v-\rho u)/s$, so
\[
\E\bigl[W\,\mathbf 1\{u>\theta\}\,\xi\bigr]
=\frac1{2s^2}\int_\theta^\infty\Bigl[W(u,+1)(1-\rho u)f_+(u)-W(u,-1)(1+\rho u)f_-(u)\Bigr]\,du .
\]
Where $1-\rho u\le0$ the integrand is nonpositive outright. Where $1-\rho u>0$, the pointwise inequality and $0\le W(u,+1)\le W(u,-1)$ give
\[
W(u,+1)(1-\rho u)f_+\;\le\;W(u,+1)(1+\rho u)f_-\;\le\;W(u,-1)(1+\rho u)f_- .
\]
\end{proof}

\begin{proof}[Proof of \cref{prop:tailconvex}]

\emph{Tail curvature.} Since $\operatorname{supp}\nu\subset[\sqrt3,\infty)$ and $|v|=1<\sqrt3$, the kink parts vanish at the atoms:
\[
\sigma(u)-\sigma(v)=a(u-v)+\int(u-\theta)_+\,d\nu(\theta),
\qquad
\sigma'(u)=a+\int\mathbf 1\{u>\theta\}\,d\nu(\theta).
\]
Expanding $\Sg_{\rm geo}=\E[(\sigma(u)-\sigma(v))\sigma'(u)\xi]$ bilinearly (Fubini applies, $\nu$ is finite and all integrands have Gaussian moments),
\[
\Sg_{\rm geo}=a^2\,\E[(u-v)\xi]
\;+\;a\!\int\!\E[(u-\theta)_+\xi]\,d\nu
\;+\;a\!\int\!\E[(u-v)\mathbf 1\{u>\theta\}\xi]\,d\nu
\;+\;\iint\!\E[(u-\theta_1)_+\mathbf 1\{u>\theta_2\}\xi]\,d\nu(\theta_1)\,d\nu(\theta_2).
\]
For the first term, $\E[u\xi]=\rho s-s\rho=0$ and $\E[v\xi]=s$, so it equals $-a^2s$. Every other term has the form $\E[W\,\mathbf 1\{u>\theta'\}\,\xi]$ with $\theta'\ge\sqrt3$ and an admissible weight. The weight $W=(u-\theta)_+$ is nonnegative and $v$-independent (and supported in $\{u>\theta\}$, so the indicator changes nothing). The weight $W=u-v$ satisfies, on $\{u>\theta'\ge\sqrt3\}$, $u-v\ge\sqrt3-1>0$ and $W(u,-1)=u+1\ge u-1=W(u,+1)$. The weight $W=(u-\theta_1)_+$ is again $v$-independent. By \cref{lem:kernel} each such term is nonpositive, so $\Sg_{\rm geo}\le-a^2s$.

\emph{Single ramp.} For $\theta\ge1$ both atoms sit at or below the kink, so $\sigma(v)=0$ and $\Sg_{\rm geo}=\E[(u-\theta)_+\xi]$. Condition on $v$ and set $\alpha_v=(\theta-\rho v)/s$, $\alpha_\pm=(\theta\mp\rho)/s$. The truncated-Gaussian identities $\E[(u-\theta)_+\mid v]=s\,\psi(\alpha_v)$ and $\E[g(u-\theta)_+\mid v]=s\,Q(\alpha_v)$, with $\psi(t):=\varphi(t)-tQ(t)$ (so that $\psi'=-Q$), give
\[
\Sg_{\rm geo}
=\frac{s^2}{2}\bigl(\psi(\alpha_+)-\psi(\alpha_-)\bigr)-\frac{\rho s}{2}\bigl(Q(\alpha_+)+Q(\alpha_-)\bigr)
=\frac{s^2}{2}\int_{\alpha_+}^{\alpha_-}Q(t)\,dt-\frac{\rho s}{2}\bigl(Q(\alpha_+)+Q(\alpha_-)\bigr).
\]
Since $\theta\ge1>\rho$ we have $\alpha_+>0$, and $Q$ is strictly convex on $(0,\infty)$ because $Q''(t)=t\varphi(t)>0$. The chord bound for convex functions and $\alpha_--\alpha_+=2\rho/s$ give
\[
\int_{\alpha_+}^{\alpha_-}Q\;<\;(\alpha_--\alpha_+)\,\frac{Q(\alpha_+)+Q(\alpha_-)}{2}
\;=\;\frac{2\rho}{s}\cdot\frac{Q(\alpha_+)+Q(\alpha_-)}{2},
\]
and the two displays combine to $\Sg_{\rm geo}<0$ for $\rho>0$. At $\rho=0$ both displays vanish ($\alpha_+=\alpha_-$), consistent with the statement.
\end{proof}

\begin{remark}[Sharpness of the pointwise mechanism]
The threshold $\sqrt3$ is sharp for the kernel inequality, since for fixed $u<\sqrt3$ it fails as $\rho\to0$ (the $k=1$ terms compare as $u^2$ versus $3$). The adversarial activation of \cref{prop:traj} places its $\sigma'$ mass at $m=1.25<\sqrt3$, where no pointwise argument by atom domination applies. \Cref{thm:convex} closes the remaining window $(-\sqrt3,\sqrt3)$ by a different route, in which the $u$-integral is evaluated and the negativity comes from cancellation (below), so no pointwise inequality below $\sqrt3$ is required. The signal is invariant under $\sigma(t)\mapsto-\sigma(-t)$ (only the symmetry of $v$ and $g$ is used), so both \cref{prop:tailconvex} and \cref{thm:convex} transfer verbatim to concave increasing activations.
\end{remark}

\subsection{Loss-weighted representation.}
The proof of \cref{thm:convex} rests on an integration by parts that converts the signal into a weighted quadratic form in the increments of $\sigma$. Throughout, computations with Gaussian tails use the incomplete moments
\begin{equation}
\label{eq:moments}
\begin{gathered}
\int_a^\infty\varphi=Q(a),\qquad
\int_a^\infty z\varphi=\varphi(a),\qquad
\int_a^\infty z^2\varphi=Q(a)+a\varphi(a),\\
\int_a^\infty z^3\varphi=(a^2{+}2)\varphi(a),\qquad
\int_a^\infty z^4\varphi=3Q(a)+(a^3{+}3a)\varphi(a).
\end{gathered}
\end{equation}

\begin{lemma}[Loss-weighted representation]
\label{lem:rep}
Define
\[
W(u):=(1+\rho^2)u-\rho u^2-\rho^3=\rho s^2+(1-\rho u)(u-\rho),
\qquad
\Delta_+(u):=\sigma(u)-\sigma(1),
\qquad
\Delta_-(u):=\sigma(-u)-\sigma(-1).
\]
For every locally Lipschitz $\sigma$ with $|\sigma(t)|+|\sigma'(t)|\le C(1+|t|)^k$,
\begin{equation}
\label{eq:repapp}
\Sg_{\rm geo}(\rho)\;=\;\frac{1}{4s^3}\int_\R\bigl[\Delta_+(u)^2+\Delta_-(u)^2\bigr]\,W(u)\,f(u)\,du .
\end{equation}
Moreover, in the standardized variable $u=\rho+sz$ one has $W(u)f(u)\,du=s^2(\rho+sz-\rho z^2)\varphi(z)\,dz$, whence
\begin{equation}
\label{eq:Wmoments}
\int_\R Wf\,du=0,
\qquad
\int_\R(u-1)^2\,Wf\,du=-2s^4 .
\end{equation}
\end{lemma}

\begin{proof}
Condition on $v$ and write $\Psi_v(u)=\tfrac12(\sigma(u)-\sigma(v))^2$, so $\Sg_{\rm geo}=\E_v\int\Psi_v'(u)\,h(u)\,f_v(u)\,du$ with $h(u)=(v-\rho u)/s$ and $f_v$ the density of $N(\rho v,s^2)$. Integrating by parts (boundary terms vanish because $\Psi_v$ has polynomial growth against a Gaussian) and using $f_v'(u)=-\tfrac{u-\rho v}{s^2}f_v(u)$, $h'=-\rho/s$,
\[
\int\Psi_v'\,h\,f_v
=\int\Psi_v\Bigl[\frac{\rho}{s}+\frac{(v-\rho u)(u-\rho v)}{s^3}\Bigr]f_v\,du
=\frac{1}{s^3}\int\Psi_v(u)\,W_v(u)\,f_v(u)\,du,
\qquad
W_v(u):=\rho s^2+(v-\rho u)(u-\rho v).
\]
For $v^2=1$, $W_{+1}=W$ and $W_{-1}(u)=W(-u)$. Substituting $u\mapsto-u$ in the $v=-1$ term and averaging over $v=\pm1$ gives \eqref{eq:repapp}. For \eqref{eq:Wmoments}, $W(\rho+sz)=s^2(\rho+sz-\rho z^2)$ by direct expansion, and with $\alpha_1:=(1-\rho)/s$ (so $s\alpha_1=1-\rho$),
\[
\E[\rho+sZ-\rho Z^2]=0,
\qquad
\E[(Z-\alpha_1)^2(\rho+sZ-\rho Z^2)]=-2\rho-2s\alpha_1=-2,
\qquad Z\sim N(0,1). \qedhere
\]
\end{proof}

The weight $W$ is positive on the window $(r_-,r_+)$, $r_\pm=\bigl[(1+\rho^2)\pm\sqrt{(1-\rho^2)(1+3\rho^2)}\bigr]/(2\rho)$, with $r_-<1<r_+$, and both squared increments vanish at $u=1$, inside the window. In the counterexample of \cref{prop:traj}, the increments of $\sigma$ are concentrated in this window. Convexity couples the increments inside the window to those in the tails, where the weight is negative, and the rest of the section makes this coupling quantitative.

\subsection{Polarization and the ramp kernel.}

Increments are linear in $\sigma$, so
\[
B(\sigma_1,\sigma_2):=\int_\R\bigl[\Delta_+^{(1)}\Delta_+^{(2)}+\Delta_-^{(1)}\Delta_-^{(2)}\bigr]Wf\,du
\]
is a symmetric bilinear form with $4s^3\,\Sg_{\rm geo}=B(\sigma,\sigma)$. By \eqref{eq:sigrep} and Fubini (all increments are dominated by $L_1(1+|u|)$),
\begin{equation}
\label{eq:polar}
4s^3\,\Sg_{\rm geo}
= a^2\,B(\ell,\ell)\;+\;2a\!\int\!B(\ell,r_\theta)\,d\nu(\theta)\;+\;\iint K(\theta,\tau)\,d\nu(\theta)\,d\nu(\tau),
\end{equation}
where $\ell(t)=t$, $r_\theta(t)=(t-\theta)_+$, and $K(\theta,\tau):=B(r_\theta,r_\tau)$. By \cref{lem:rep}, $\Delta_\pm^{(\ell)}=\pm(u-1)$ and $B(\ell,\ell)=2\int(u-1)^2Wf=-4s^4$. \Cref{thm:convex} therefore reduces to the following proposition.

\begin{proposition}[Kernel negativity]
\label{prop:kernelneg}
For every $\rho\in(0,1)$ and all $\theta,\tau\in\R$, $K(\theta,\tau)<0$ and $B(\ell,r_\tau)<0$.
\end{proposition}

The increments of a ramp $r_{\theta}$ take three shapes:
\begin{equation}
\label{eq:ramptable}
\begin{array}{l|l|l}
 & \Delta_+(u)=(u-\theta)_+-(1-\theta)_+ & \Delta_-(u)=(-u-\theta)_+-(-1-\theta)_+\\\hline
\theta\ge1 & (u-\theta)_+ & (-u-\theta)_+\\
\theta\in[-1,1) & u-1\ \text{on }u\ge\theta;\quad \theta-1\ \text{on }u<\theta & (-u-\theta)_+\\
\theta<-1 & u-1\ \text{on }u\ge\theta;\quad \theta-1\ \text{on }u<\theta & 1-u\ \text{on }u\le-\theta;\quad 1+\theta\ \text{on }u>-\theta\\
\ell & u-1 & 1-u
\end{array}
\end{equation}
We prove \cref{prop:kernelneg} for $\theta\le\tau$ (K is symmetric), splitting at $\tau\ge1$, $\tau\in[-1,1)$, and $\tau<-1$, with the linear direction $\ell$ handled as the formal end $\theta=-\infty$ of the table.

\subsection{Closed forms.}

Write $M(u):=W(u)f(u)+W(-u)f(-u)$ and, for $\tau\in\R$,
\[
\alpha:=\frac{\tau-\rho}{s},\qquad \beta:=\frac{\tau+\rho}{s},\qquad
\beta_1:=\frac{1+\rho}{s},\qquad \alpha_1:=\frac{1-\rho}{s}=\frac1{\beta_1},
\]
so that $\beta-\alpha=2\rho/s$ and $\alpha\beta=(\tau^2-\rho^2)/s^2\ge1\iff\tau\ge1$.

\begin{lemma}[Closed forms]
\label{lem:scalars}
For all $x,\tau\in\R$, with all integrals over $u$:
\begin{align*}
\text{(i)}\quad& G_0(x):=\int_{-\infty}^{x}Wf\,du=s(\rho x-1)\,\varphi\Bigl(\frac{x-\rho}{s}\Bigr);
\qquad\text{in particular } G_0(x)<0 \text{ for } x<1/\rho .\\
\text{(ii)}\quad& A_1(\tau):=\int_\tau^\infty(u-\tau)M\,du
=-s^4\Bigl[\frac{(\beta-\alpha)(\varphi(\alpha)+\varphi(\beta))}{2}-\int_\alpha^\beta\varphi\Bigr].\\
\text{(iii)}\quad& A_2(\tau):=\int_\tau^\infty(u-\tau)^2M\,du
=-2s^5\int_\alpha^\beta\Bigl(\frac{\alpha+\beta}{2}-t\Bigr)\varphi(t)\,dt .\\
\text{(iv)}\quad& T_\times(\tau):=\int_\tau^\infty(u-\tau)\,W(-u)f(-u)\,du=-s^3\bigl(sQ(\beta)+\rho\varphi(\beta)\bigr)<0 ;\\
\text{(v)}\quad& E_-:=\int_{-\infty}^{-1}(-u-1)Wf\,du=-s^3\bigl(sQ(\beta_1)+\rho\varphi(\beta_1)\bigr)<0 .
\end{align*}
\end{lemma}

\begin{proof}
All parts are computations with \eqref{eq:moments}. In the variables $z=(u-\rho)/s$ and $\zeta=(u+\rho)/s$,
\[
W(u)f(u)\,du=s^2(\rho+sz-\rho z^2)\,\varphi(z)\,dz,
\qquad
W(-u)f(-u)\,du=s^2(\rho-s\zeta-\rho\zeta^2)\,\varphi(\zeta)\,d\zeta .
\]
(i) The right side vanishes at $-\infty$, and its derivative is
\[
\frac{d}{dx}\,s(\rho x-1)\,\varphi\Bigl(\frac{x-\rho}{s}\Bigr)
=\varphi\Bigl(\frac{x-\rho}{s}\Bigr)\Bigl[s\rho-\frac{(\rho x-1)(x-\rho)}{s}\Bigr]
=W(x)f(x) .
\]
(ii) By \eqref{eq:moments},
\[
\int_\alpha^\infty(z-\alpha)(\rho+sz-\rho z^2)\varphi\,dz=sQ(\alpha)-\rho\varphi(\alpha),
\qquad
\int_\beta^\infty(\zeta-\beta)(\rho-s\zeta-\rho\zeta^2)\varphi\,d\zeta=-sQ(\beta)-\rho\varphi(\beta),
\]
so
\[
A_1=s^3\Bigl[s\bigl(Q(\alpha)-Q(\beta)\bigr)-\rho\bigl(\varphi(\alpha)+\varphi(\beta)\bigr)\Bigr].
\]
Now use $Q(\alpha)-Q(\beta)=\int_\alpha^\beta\varphi$ and $\rho/s=(\beta-\alpha)/2$.
(iii) The same template with the second-order factors $(z-\alpha)^2$ and $(\zeta-\beta)^2$ gives
\[
A_2/s^4=-2\tau Q(\alpha)+2s\varphi(\alpha)+2\tau Q(\beta)-2s\varphi(\beta)
=-2s\int_\alpha^\beta\Bigl(\frac{\alpha+\beta}{2}-t\Bigr)\varphi(t)\,dt ,
\]
using $2\rho+2s\alpha=2s\beta-2\rho=2\tau$ in the first equality and $s\cdot\frac{\alpha+\beta}{2}=\tau$ in the second.
(iv) is the $\beta$-integral displayed in (ii) times $s^3$, and (v) is the same computation at $\beta_1$.
\end{proof}

\subsection{Two one-dimensional inequalities.}

\begin{lemma}[Trapezoid inequality for $\varphi$]
\label{lem:trap}
If $0<\alpha\le\beta$ and $\alpha\beta\ge1$, then
$\int_\alpha^\beta\varphi\;\le\;\tfrac{\beta-\alpha}{2}\,\bigl(\varphi(\alpha)+\varphi(\beta)\bigr)$,
with strict inequality if $\alpha<\beta$. Consequently $A_1(\tau)\le0$ for every $\tau\ge1$, with strict inequality for $\rho\in(0,1)$.
\end{lemma}

\begin{proof}
Let $D(\alpha,\beta)$ be the right side minus the left. First,
\[
\frac{\partial D}{\partial\beta}
=\tfrac12\bigl[\varphi(\alpha)-\varphi(\beta)-\beta(\beta-\alpha)\varphi(\beta)\bigr]
=\tfrac12\varphi(\beta)\bigl[e^{y}-1-\beta(\beta-\alpha)\bigr],
\qquad y:=\tfrac{(\beta-\alpha)(\beta+\alpha)}{2}\ge0 .
\]
Using $e^y\ge1+y+\tfrac{y^2}2$,
\[
e^y-1-\beta(\beta-\alpha)\;\ge\;(\beta-\alpha)\Bigl[\frac{\alpha+\beta}{2}-\beta\Bigr]+\frac{(\beta-\alpha)^2(\alpha+\beta)^2}{8}
=\frac{(\beta-\alpha)^2\bigl[(\alpha+\beta)^2-4\bigr]}{8}\;\ge\;0,
\]
because $\alpha+\beta\ge2\sqrt{\alpha\beta}\ge2$ by AM--GM. So $D$ is nondecreasing in $\beta$ throughout the constraint region, and it suffices to check the boundary $\beta=\max(\alpha,1/\alpha)$. If $\alpha\ge1$ this is the diagonal, where $D=0$. If $\alpha<1$, set $h(\alpha):=D(\alpha,1/\alpha)$. Then $h(1)=0$ and, differentiating and collecting terms,
\[
h'(\alpha)=\frac{1-\alpha^4}{2\alpha^4}\,\bigl[\varphi(1/\alpha)-\alpha^2\varphi(\alpha)\bigr].
\]
Now, for $\alpha\in(0,1]$,
\[
\log\frac{\varphi(1/\alpha)}{\varphi(\alpha)}=\frac{\alpha^2-\alpha^{-2}}{2}\le2\log\alpha ,
\]
since $g(\alpha):=\frac{\alpha^2-\alpha^{-2}}{2}-2\log\alpha$ has $g(1)=0$ and $g'(\alpha)=(\alpha^2-1)^2/\alpha^3\ge0$. Hence $\varphi(1/\alpha)\le\alpha^2\varphi(\alpha)$, $h'\le0$ on $(0,1)$, and $h\ge h(1)=0$. Strictness for $\alpha<\beta$ follows since $e^y>1+y+y^2/2$ for $y>0$. The consequence is \cref{lem:scalars}(ii) with $\alpha\beta\ge1\iff\tau\ge1$, and for $\rho\in(0,1)$ one has $\beta-\alpha=2\rho/s>0$.
\end{proof}

\begin{lemma}[Truncated-mean inequality]
\label{lem:mean}
$A_2(\tau)<0$ for every $\tau>0$ and $\rho\in(0,1)$.
\end{lemma}

\begin{proof}
By \cref{lem:scalars}(iii) it suffices that $\int_\alpha^\beta(m-t)\varphi(t)\,dt>0$ for $m=\frac{\alpha+\beta}2=\tau/s>0$. Pairing $t=m\pm r$,
\[
\int_\alpha^\beta(m-t)\varphi(t)\,dt=\int_0^{(\beta-\alpha)/2}r\,\bigl[\varphi(m-r)-\varphi(m+r)\bigr]\,dr\;>\;0,
\]
since $(m-r)^2\le(m+r)^2$ with strict inequality for $mr>0$. The mean of a Gaussian truncated to an interval right of the mode lies strictly below the midpoint.
\end{proof}

\Cref{lem:mean} recovers the single-ramp part of \cref{prop:tailconvex} and extends it to every knot $\tau\ge1$ at the scalar level. \Cref{lem:trap} is its first-order companion, and it holds under the constraint $\alpha\beta\ge1$, which is equivalent to $\tau\ge1$.

\subsection{The far region: $\tau\ge1$.}

\begin{lemma}[Far region]
\label{lem:far}
Let $\tau\ge1$ and $\theta\in\{\ell\}\cup(-\infty,\tau]$. Then
\[
K(\theta,\tau)\;
\begin{cases}
=A_2+(\tau-\theta)A_1, & \theta\in[1,\tau],\\
\le A_2+(\tau-1)A_1, & \theta\in[-1,1),\\
=A_2+(\tau-1)A_1+2\,T_\times, & \theta\le-1\ \text{or}\ \theta=\ell,
\end{cases}
\]
all evaluated at $\tau$. In particular $K(\theta,\tau)<0$ whenever $\max(\theta,\tau)\ge1$.
\end{lemma}

\begin{proof}
$\Delta_+^{(\tau)}=(u-\tau)_+$ and $\Delta_-^{(\tau)}=(-u-\tau)_+$ are supported on $[\tau,\infty)$ and $(-\infty,-\tau]$, so only those ranges contribute. On the second range, substitute $u\mapsto-u$, which turns the weight into $W(-u)f(-u)$. By \eqref{eq:ramptable}, for $u\ge\tau$,
\[
\Delta_+^{(\theta)}(u)=\begin{cases}u-\theta, & \theta\in[1,\tau],\\ u-1, & \theta<1\ \text{or}\ \theta=\ell,\end{cases}
\qquad\quad
\Delta_-^{(\theta)}(-u)=\begin{cases}u-\theta, & \theta\in[-1,\tau],\\ u+1, & \theta\le-1\ \text{or}\ \theta=\ell,\end{cases}
\]
where for $\theta\le-1$ we used that the reflected argument lies in $(-\infty,-\tau]\subseteq(-\infty,-\theta]$, since $-\tau\le-1<1\le-\theta$. For $\theta\in[1,\tau]$ the two ranges combine, by $(u-\theta)=(u-\tau)+(\tau-\theta)$, into
\[
K(\theta,\tau)=\int_\tau^\infty(u-\theta)(u-\tau)\,M(u)\,du=A_2(\tau)+(\tau-\theta)A_1(\tau) .
\]
For $\theta\in[-1,1)$, since $u-\theta\ge u-1\ge0$ on $u\ge\tau$ and $W(-u)f(-u)\le0$,
\[
K(\theta,\tau)=\int_\tau^\infty(u-\tau)\bigl[(u-1)\,W(u)f(u)+(u-\theta)\,W(-u)f(-u)\bigr]\,du
\;\le\;\int_\tau^\infty(u-\tau)(u-1)\,M(u)\,du .
\]
For $\theta\le-1$ or $\theta=\ell$, writing $u+1=(u-1)+2$,
\[
K(\theta,\tau)=\int_\tau^\infty(u-\tau)\bigl[(u-1)\,W(u)f(u)+(u+1)\,W(-u)f(-u)\bigr]\,du
=A_2+(\tau-1)A_1+2\,T_\times .
\]
Negativity follows from $A_2<0$ (\cref{lem:mean}), $A_1\le0$ (\cref{lem:trap}, using $\tau\ge1$), $\tau-\theta\ge0$, and $T_\times<0$ (\cref{lem:scalars}(iv)).
\end{proof}

\subsection{The middle region: $\tau\in[-1,1)$.}

For $c\in(-1,1]$ let $H_c(t):=\mathbf 1\{t\ge c\}$, which we use only through its increments, with $\Delta_+^{(H_c)}=-\mathbf 1\{u<c\}$ and $\Delta_-^{(H_c)}=\mathbf 1\{u\le-c\}$. For $c\le-1$, $\Delta_-^{(H_c)}=-\mathbf 1\{u>-c\}$ (the single point $c=-1$ is $dc$-negligible in every integral below). Ramps decompose into steps. As increments, $r_\theta=r_1+\int_\theta^1H_c\,dc$ for every $\theta<1$, and $B$ extends bilinearly with Fubini.

\begin{lemma}[Middle region]
\label{lem:mid}
The two cases are
\[
\begin{aligned}
c,c'\in(-1,1]:&\qquad B(r_1,H_c)=E_-,&\quad B(H_c,H_{c'})&=G_0(c\wedge c')+G_0(-(c\vee c'))\le0,\\
c\le-1<c'\le1:&\qquad B(r_1,H_c)=0,&\quad B(H_c,H_{c'})&=G_0(c)\le0.
\end{aligned}
\]
Consequently, for $-1\le\theta\le\tau<1$,
\[
K(\theta,\tau)=K(1,1)+(2-\theta-\tau)E_-+\int_\theta^1\!\!\int_\tau^1\bigl[G_0(c\wedge c')+G_0(-(c\vee c'))\bigr]\,dc'\,dc\;\le\;K(1,1)=A_2(1)<0,
\]
and for $\theta\le-1$ or $\theta=\ell$ and $\tau\in[-1,1)$,
$K(\theta,\tau)=K(-1,\tau)+(1-\tau)\int_\theta^{-1}G_0(c)\,dc\le K(-1,\tau)<0$.
\end{lemma}

\begin{proof}
For $c\in(-1,1]$, the $\Delta_+$ product in $B(r_1,H_c)$ is $(u-1)_+\mathbf 1\{u<c\}=0$ since $c\le1$, and the $\Delta_-$ product is $(-u-1)_+\mathbf 1\{u\le-c\}=(-u-1)_+$ since $-c\ge-1$. Hence
\[
B(r_1,H_c)=\int_{-\infty}^{-1}(-u-1)\,Wf\,du=E_- ,
\]
independent of $c$. For $c\le-1$ the $\Delta_-$ product is $-(-u-1)_+\mathbf 1\{u>-c\}$, whose support $\{u\le-1\}\cap\{u>-c\ge1\}$ is empty, so $B(r_1,H_c)=0$. Likewise, for $c,c'\in(-1,1]$,
\[
B(H_c,H_{c'})=\int\mathbf 1\{u<c\wedge c'\}\,Wf\,du+\int\mathbf 1\{u\le-(c\vee c')\}\,Wf\,du
=G_0(c\wedge c')+G_0(-(c\vee c')),
\]
while for $c\le-1<c'\le1$ the second support is empty and $B(H_c,H_{c'})=G_0(c)$. Nonpositivity is \cref{lem:scalars}(i), since every argument is $\le1<1/\rho$. The first display of the lemma now follows from bilinearity and Fubini, with $K(1,1)=A_2(1)<0$ by \cref{lem:far,lem:mean} and $E_-<0$ by \cref{lem:scalars}(v). The second is the same disintegration from $-1$ down to $\theta$, with the $c\le-1$ values just computed, and the case $\theta=\ell$ follows by monotone convergence of the increments as $\theta\to-\infty$.
\end{proof}

\subsection{The left region: $\tau<-1$.}

\begin{lemma}[Left region]
\label{lem:left}
Let $\tau<-1$ and $\theta\in\{\ell\}\cup(-\infty,\tau]$. Then
\[
K(\theta,\tau)\;\le\;-4s^4+J_L+J_R,
\qquad
J_L:=\int_{-\infty}^{-1}(u-1)^2(-W)f\,du,
\qquad
J_R:=\int_{r_+}^{\infty}(u-1)^2(-W)f\,du ,
\]
and $J_L+J_R<3s^4$ for every $\rho\in(0,1)$. Hence $K(\theta,\tau)<-s^4$.
\end{lemma}

\begin{proof}
\emph{Step 1: pointwise bound.} Write $a'=-\tau>1$ and $b'=-\theta\in[a',\infty]$ ($b'=\infty$ for $\theta=\ell$). From \eqref{eq:ramptable}, the integrand factor
\[
P:=\Delta_+^{(\theta)}\Delta_+^{(\tau)}+\Delta_-^{(\theta)}\Delta_-^{(\tau)}
\]
equals
\[
\begin{gathered}
(1-u)^2+(1{+}a')(1{+}b')\ \ (u<-b');\qquad
(1-u)(2-u+a')\ \ (-b'\le u<-a');\qquad
2(u-1)^2\ \ (|u|\le a');\\
(u-1)(u+a'-2)\ \ (a'<u\le b');\qquad
(u-1)^2+(1{-}a')(1{-}b')\ \ (u>b').
\end{gathered}
\]
Set $N:=P-2(u-1)^2$, so that $N=0$ on the middle piece and, piece by piece,
\[
\begin{aligned}
u<-b':&\quad N=(1{+}a')(1{+}b')-(1-u)^2\in[-(u-1)^2,\,0], && \text{since }1-u>1+b'\ge\sqrt{(1{+}a')(1{+}b')};\\
-b'\le u<-a':&\quad N=(1-u)(u+a')\in[-(u-1)^2,\,0], && \text{since }0\le-u-a'<1-u;\\
a'<u\le b':&\quad N=(u-1)(a'-u)\in[-(u-1)^2,\,0], && \text{since }0\le u-a'<u-1;\\
u>b':&\quad N=(1{-}a')(1{-}b')-(u-1)^2\in[-(u-1)^2,\,0], && \text{since }(a'-1)(b'-1)\le(b'-1)^2\le(u-1)^2 .
\end{aligned}
\]
A positive contribution $NW\!f>0$ therefore requires $W<0$, i.e.\ $u<r_-$ or $u>r_+$. The two supports of $N$ lie in $\{u\le-a'\}\subset\{u\le-1\}$ and in $\{u>a'\}\subset\{u>1\}$, and $r_-<1<r_+$, so the positive contributions are confined to $\{u\le-1\}$ and $\{u>r_+\}$, and on both, $|N|\le(u-1)^2$. Hence
\[
\int NW\!f\,du\;\le\;\int_{-\infty}^{-1}(u-1)^2(-W)f\,du+\int_{r_+}^\infty(u-1)^2(-W)f\,du=J_L+J_R,
\]
and $K=\int PW\!f=2\int(u-1)^2W\!f+\int NW\!f\le-4s^4+J_L+J_R$ by \eqref{eq:Wmoments}.

\emph{Step 2: closed forms.} With $z_+:=(r_+-\rho)/s=\bigl[s+\sqrt{s^2+4\rho^2}\bigr]/(2\rho)$ the positive root of $\rho z^2-sz-\rho$, and $\alpha_1=1/\beta_1\in(0,1)$, the moment table \eqref{eq:moments} together with $s\beta_1=1+\rho$, $s\alpha_1=1-\rho$, $\alpha_1\beta_1=1$, and (for $J_R$) the reduction $z_+^2=(s/\rho)z_++1$, gives
\[
J_L=s^4\bigl[2Q(\beta_1)+\varphi(\beta_1)P_L\bigr],\qquad
P_L=\rho\beta_1^3+s\beta_1^2+4\rho\beta_1+3\rho\beta_1^{-1}+4s+s\beta_1^{-2},
\]
\[
J_R=s^4\bigl[2Q(z_+)+\varphi(z_+)P_R\bigr],\qquad
P_R=(3+\alpha_1^2)\,\rho z_+-(2+\alpha_1^2)\,s-4\alpha_1\rho\;\le\;(3+\alpha_1^2)\,\rho z_+ .
\]

\emph{Step 3: elementary estimate.} We use the elementary facts
\[
\begin{gathered}
x\varphi(x)\le\varphi(1)<0.2420\ \ (\text{decreasing on }x\ge1),\qquad
x^2\varphi(x)\le2\varphi(\sqrt2)<0.2960\ \ (\text{decreasing on }x\ge\sqrt2),\\
x^3\varphi(x)\le3\sqrt3\,\varphi(\sqrt3)<0.4630,
\end{gathered}
\]
together with $Q(1)<0.1587$, $\beta_1\ge1$, $z_+\ge\max(1,s/\rho)$, $\alpha_1\le1$, and $a\rho+bs\le\sqrt{a^2+b^2}$. If $\rho\le2/5$, then $z_+\ge s/\rho\ge\sqrt{21}/2>2.29$, and
\[
J_R/s^4\le2Q(2.29)+4\rho\cdot2.29\,\varphi(2.29)<0.023+1.6\cdot0.067<0.14,
\qquad
J_L/s^4\le0.318+2.157\rho+1.506s<2.69,
\]
bounding $P_L$ term by term as
\[
0.318=2Q(1),\qquad 2.157=0.463+0.968+0.726,\qquad 1.506=0.296+1.210,
\]
and the sum is below $2.83$. If $\rho\ge2/5$, then $\beta_1\ge1.4/\sqrt{0.84}>1.52$ and $\alpha_1^2\le3/7$, so with $Q(1.52)<0.065$, $\varphi(1.52)<0.126$, $1.52\,\varphi(1.52)<0.192$, and $1.52^2\varphi(1.52)<0.291$,
\[
J_L/s^4\le0.130+\bigl[0.463+4(0.192)+3(0.655)(0.126)\bigr]\rho+\bigl[0.291+(4+\tfrac37)(0.126)\bigr]s
\le0.130+1.479\rho+0.850s,
\]
\[
J_R/s^4\le2Q(1)+(3+\tfrac37)\,\varphi(1)\,\rho\le0.318+0.830\rho,
\qquad\text{so}\qquad
(J_L+J_R)/s^4\le0.448+\sqrt{2.309^2+0.850^2}<2.91 .
\]
In both cases $J_L+J_R<3s^4$.
\end{proof}

\subsection{Assembly.}

\begin{proof}[Proof of \cref{prop:kernelneg} and \cref{thm:convex}]
By symmetry take $\theta\le\tau$ (with $\ell$ as the left end). The case $\tau\ge1$ is \cref{lem:far}, the case $\tau\in[-1,1)$ is \cref{lem:mid}, and the case $\tau<-1$ is \cref{lem:left}. Each case gives strict negativity, and $B(\ell,r_\tau)$ is covered by the $\theta=\ell$ clauses. For the theorem, every term of \eqref{eq:polar} beyond $a^2B(\ell,\ell)=-4a^2s^4$ is nonpositive, so $\Sg_{\rm geo}\le-a^2s$. For strictness when $\nu\neq0$, note that $K$ is continuous (dominated convergence) and strictly negative, so for any $\theta_0\in\mathrm{supp}\,\nu$ and small $r>0$,
\[
\iint_{[\theta_0-r,\theta_0+r]^2}K\,d\nu\,d\nu\;\le\;-c\,\nu\bigl([\theta_0-r,\theta_0+r]\bigr)^2\;<\;0,
\]
while all other terms are $\le0$. If $\nu=0$ then $\sigma$ is affine with slope $a$, and $a>0$ because $\sigma(1)>\sigma(-1)$, so $\Sg_{\rm geo}=-a^2s<0$.
\end{proof}

\begin{proof}[Proof of the learnability claim of \cref{thm:convex}]
Fix $\delta_\rho\in(0,\tfrac12)$ small enough that $\{\rho\ge1-\delta_\rho\}$ lies in the basin of Phase 2 below. By \cref{thm:convex}, continuity of $\rho\mapsto\Sg_{\rm geo}(\rho)$, and the endpoint value $\Sg_{\rm geo}(0)=-\E[\sigma'(g)]c_1^*<0$ (with $c_1^*=\tfrac12(\sigma(1)-\sigma(-1))>0$), the signal floor
\[
\alpha_0:=\min_{\rho\in[0,1-\delta_\rho]}\bigl(-\Sg_{\rm geo}(\rho)\bigr)
\]
is strictly positive, and $\alpha_0\ge a^2\sqrt{\delta_\rho}$ when $a>0$ (for $a=0$, e.g.\ softplus, $\alpha_0>0$ by continuity and compactness, without an explicit constant).

\emph{Phase 1.} This is the proof of \cref{prop:traj}(ii) with the drift sign reversed. \Cref{lem:deloc} holds for any target, and \cref{lem:sparsegeo} extends from $\rho\le4/5$ to $\rho\le1-\delta_\rho$ with a constant $C(L,\delta_\rho)$, since its proof uses only $\rho/s\le(1-\delta_\rho)/\sqrt{2\delta_\rho-\delta_\rho^2}$. It also extends to $\rho\in[-\tfrac12,0]$ verbatim, the coefficients entering only through their moduli, which covers the initialization range as in \cref{app:sgd}. Hence $\Sg(w_t,e_1)\le-\tfrac34\alpha_0$ along the trajectory for $d\ge d_0\,\mathrm{polylog}$. The one-step expansion of \cref{app:sgd} then gives conditional drift at least $\eta\alpha_0/4$ toward the target, and Bernstein's inequality for the conditionally sub-exponential increments shows that $\rho_t$ moves from $\rho_0\ge-O(\sqrt{\log d/d})$ to $1-\delta_\rho$ within $O(d/\alpha_0)$ steps with probability $1-\delta-2e^{-\Omega(d)}$.

\emph{Phase 2.} At $w^*=e_1$, for $z\perp e_1$, independence of $x_1$ and $x_{-1}$ gives
\[
z^\top\nabla_S^2\mathcal L(e_1)\,z=\E\bigl[\sigma'(x_1)^2\,(z^\top x)^2\bigr]=\tfrac12\bigl(\sigma'(1)^2+\sigma'(-1)^2\bigr)\,\|z\|^2 ,
\]
a strong-convexity constant $\mu>0$. The Phase 2 argument of \cref{app:sgd}, basin confinement and contraction, then applies verbatim with $K=1$. The total is $T=O\bigl(d\,\alpha_0^{-1}+\kappa\,d\log(1/\varepsilon)\bigr)$, the rate of \cref{thm:main}.
\end{proof}

\begin{remark}[Toward general symmetric laws]
\label{rem:generalv}
The proof of \cref{lem:rep} does not use $v^2=1$ until the last line. For any symmetric unit-variance projection $v$ (any $w^*$ under a symmetric product law),
\[
\Sg_{\rm geo}=\frac{1}{2s^3}\,\E_v\!\int(\sigma(u)-\sigma(v))^2\,W_v(u)\,f_v(u)\,du,
\qquad W_v(u)=\rho s^2+(v-\rho u)(u-\rho v),
\]
with $f_v$ the $N(\rho v,s^2)$ density, and the polarized ramp kernel is defined the same way. We scanned this kernel for the two-sparse law of \cref{prop:pairwise} ($v\in\{\pm(c{+}s),\pm(c{-}s)\}$) and the three-sparse equal-weight law, over $\theta,\tau\in[-6,6]$ and $\rho\in[0.02,0.98]$, and it is negative at every grid point, with the maximum attained only in the degenerate limit far in the tail. Closing \cref{conj:convex} in general amounts to proving this kernel negativity with the atoms of $v$ replacing $\pm1$. The region structure above is expected to persist, with one far/middle/left split per atom pair.
\end{remark}

\subsection{Convex scan.}
The scan reported in the main text uses activations
\[
\sigma'(t)=\gamma_0+\sum_{i\le k}\gamma_i\;\mathrm{logistic}\Bigl(\frac{t-c_i}{b_i}\Bigr),
\qquad \gamma_i>0,\ k\le3 ,
\]
so that $\sigma''\ge0$. Random parameters are drawn log-uniformly, $\gamma_0\in[10^{-2.5},10^{-0.8}]$, $\gamma_i\in[10^{-0.5},10^{0.8}]$, $b_i\in[10^{-1.3},10^{-0.2}]$, with $c_i\in[-2.5,2.5]$ uniform and $k$ uniform on $\{1,2,3\}$, with $700$ configurations from a fixed seed. The two sparse-target families are $v\sim\mathrm{Unif}\{\pm1\}$ (the target $w^*=e_1$ of \cref{prop:traj}) and the two-sparse law $v\in\{\pm(c+s),\pm(c-s)\}$ with probability $\tfrac14$ each, $c=\cos\tfrac\pi6$, $s=\sin\tfrac\pi6$ (the pair of \cref{prop:pairwise}). Each configuration is scanned over a $13$-point grid in $\rho\in[0,0.9]$ with integration step $\min(0.004,\,b_{\min}\sqrt{1-0.9^2}/30)$, resolved below the narrowest component at the largest $\rho$. The maximum observed value is $-5.1\times10^{-5}$, and no configuration produced a positive value at any $\rho$. The $\rho$-grid is coarse ($13$ points), so the scan alone does not exclude positive windows narrower than the grid spacing, while \cref{lem:endpoints} covers neighbourhoods of the endpoints. For the Rademacher family the scan now confirms \cref{thm:convex} (the near-zero maxima match the floor $-a^2\sqrt{1-\rho^2}$ at the smallest sampled $\gamma_0$). For the two-sparse family it is evidence for \cref{conj:convex}, not a proof.

\subsection{Verification.}
We verify numerically the representation \eqref{eq:repapp} against direct quadrature for linear, softplus, ReLU, ramp, and the adversarial activation of \cref{prop:traj} (agreement to $8$ digits, including the certified value $+0.0078175$ at $\rho=0.64$), each closed form of \cref{lem:scalars} and of Step~2 of \cref{lem:left}, the identities of \cref{lem:far,lem:mid}, the signs of $A_1$, $A_2$, $A_2+(\tau-1)A_1$, and $B(\ell,r_\tau)$ on dense grids, the bound $J_L+J_R<3s^4$ (the true maximum of $(J_L+J_R)/s^4$ is $1.77$, at $\rho\to0$), and global kernel negativity on a $322^2$ grid of knots, including the linear direction, for $53$ values of $\rho$.

\section{Label Noise, Sub-Gaussian, and Heavy-Tailed Inputs}
\label{app:extensions}

\subsection{Additive label noise}
Labels are $y_t=\sigma(v_t)+\zeta_t$ with $\zeta_t$ independent of $x_t$ and of the past, $\E\zeta_t=0$ and $\|\zeta_t\|_{\psi_2}\le\sigma_\zeta$. SGD uses $\tilde h_t=(\sigma(u_t)-y_t)\,\sigma'(u_t)$.

\begin{proposition}[Noisy labels]
\label{prop:noise}
Under the assumptions of \cref{thm:main} with additive noise as above, \cref{lem:deloc} and Phase 1 hold as stated, with constants depending additionally on $\sigma_\zeta$. At constant step size, Phase 2 converges geometrically to a noise floor proportional to the step, and a halving schedule reaches $\E\|w_T-w^*\|^2\le\varepsilon$ after
\[
T\;=\;O\Bigl(d\,\mathrm{polylog}(d/\varepsilon)\;+\;C_\sigma'\,\frac{d\,\sigma_\zeta^2}{\varepsilon}\Bigr)
\]
steps, the optimal $\sigma_\zeta^2/\varepsilon$ scaling for strongly convex stochastic approximation.
\end{proposition}

\begin{proof}
Given three observations, the claim follows from \cref{app:sgd} by bookkeeping.

(1) \emph{Drift is unchanged.} $\tilde h_t=h_t-\zeta_t\sigma'(u_t)$ and $\zeta_t$ is mean-zero and independent of $(x_t,\mathcal F_t)$, so $\E[\tilde h_tx_t\mid\mathcal F_t]=\E[h_tx_t\mid\mathcal F_t]$. Hence the conditional drift of every quantity in the analysis, including the correlation $\rho_t$ and each coordinate $w_{t,j}$, equals its noiseless value. Likewise the population loss becomes $\mathcal L_\zeta(w)=\mathcal L(w)+\tfrac12\E\zeta^2$, with the same minimizer and Riemannian Hessian, so the local strong convexity constant $\mu$ is untouched.

(2) \emph{Concentration constants inflate by $(1+\sigma_\zeta)^2$.} The new increment contributions are products of the conditionally sub-Gaussian variable $\zeta_t$ with linear forms of $x_t$, hence conditionally sub-exponential with $\psi_1$-norm $C(1+\sigma_\zeta)\eta$, and Bernstein's inequality applies as in \cref{app:sgd}. In \cref{lem:deloc}, the coordinate drift $\bar g_{t,j}$ is unchanged by (1). The martingale part gains the term $\zeta_t\sigma'(u_t)x_{t,j}$, which we handle by adding the truncation event $\{|\zeta_t|\le C\sigma_\zeta\sqrt{\log(T/\delta)}\}$ to Step 0 and repeating Steps 2--5 verbatim.

(3) \emph{Phase 2 with a noise floor.} By independence,
\[
\E[\|\tilde g_t\|^2\mid w_t]\le 2C_\sigma d\,\mathcal L(w_t)+4\sigma_\zeta^2\|\sigma'\|_\infty^2\,d ,
\]
which is strong growth plus an additive term. Basin confinement is unchanged, since the drift on the band does not depend on the noise and the noise only inflates the $\psi_1$-norm of the increments. The contraction of \cref{app:sgd} at step $\eta=c/d$ becomes
\[
\E\bigl[\mathcal L(w_t)\,\mathbf 1\{w_s\in\mathcal B\ \forall s\le t\}\ \big|\ \mathcal F_\tau\bigr]\;\le\;\Bigl(1-\frac{c\,\mu^2}{8\beta_Rd}\Bigr)^{t-\tau}\mathcal L(w_\tau)\;+\;C\,\frac{c\,\beta_R\,\sigma_\zeta^2\|\sigma'\|_\infty^2}{\mu^2}\,,
\]
geometric convergence to a floor proportional to the step size. Halving $c$ each time the floor is reached, and converting $\mathcal L$ to $\|w-w^*\|^2$ through strong convexity, yields the stated $T$ with $C_\sigma'$ collecting the powers of $\|\sigma'\|_\infty$ and $1/\mu$ \citep{bottou2018optimization}.
\end{proof}

\subsection{Sub-Gaussian components}

\begin{proposition}[Sub-Gaussian inputs]
\label{prop:subg}
\Cref{lem:deloc}, and with it \cref{thm:main,thm:symmetric}, hold when the boundedness $|x_j|\le K$ in \cref{ass:input} is replaced by $\|x_j\|_{\psi_2}\le K$. Constants then depend on the $\psi_2$-norm, and the bounds and thresholds acquire additional $\mathrm{polylog}(dT/\delta)$ factors. In particular, Gaussian inputs are covered since the product-law statements contain the Gaussian baseline as a special case.
\end{proposition}

\begin{proof}
The population-level lemmas (\cref{lem:stein,lem:lindeberg}) require only moment bounds, which sub-Gaussian laws supply. Boundedness enters only the trajectory analysis of \cref{app:deloc} and the martingale steps of \cref{app:sgd}, in four places, each with a standard replacement.

(1) \emph{Truncation.} Add to $E_{\mathrm{tr}}$ the events $\{\|x_t\|^2\le CK^2d\}$ and $\{|x_{t,j}|\le CK\sqrt{\log(dT/\delta)}\}$. The first fails with probability $e^{-cd}$ (Bernstein for the quadratic form), the second with probability $\le\delta/(8T)$ after a union bound over $j$. Conditionally on $\mathcal F_t$, $u_t$ and $v_t$ are sub-Gaussian sums, so the threshold $\theta$ changes only by constants.

(2) \emph{Weight window.} The pointwise bound $\|x_t\|^2\le K^2d$ is used only on the truncation event, where it holds with $CK^2d$, and the conditional moment bounds already use only second and fourth moments.

(3) \emph{Coordinate drift.} The Lagrange remainder with $|\zeta_j|\le K$ is replaced by the integral form of the Taylor remainder, bounded through $\E|x_{t,j}|^3\le CK^3$, and the self-referential structure of the drift bound is unchanged.

(4) \emph{Martingale parts.} Increments are conditionally sub-exponential rather than bounded. Freedman's inequality is replaced by Bernstein's inequality for martingales with conditionally sub-exponential increments, the tool already used in \cref{app:sgd}, at the price of the stated $\mathrm{polylog}$ factors.

Phase 2 uses only moment bounds, the truncation event $\{\|x_t\|^2\le2K^2d\}$, and Bernstein's inequality, and is otherwise unchanged.
\end{proof}

\subsection{Heavy-tailed components}

Boundedness (or sub-Gaussianity) can be replaced by finitely many moments, at the price of polynomial rather than exponential confidence and, for the fewest moments, a weaker delocalization exponent. Both degradations vanish as more moments become available, and every exponent below degenerates simultaneously at $p=4$.

\begin{assumption}[Heavy-tailed inputs]
\label{ass:heavy}
$x$ has independent components with $\E x_i=0$, $\E x_i^2=1$, and $\beta_p:=\max_i\E|x_i|^p<\infty$ for some $p>4$.
\end{assumption}

\begin{proposition}[Heavy-tailed inputs]
\label{prop:heavy}
Let \cref{ass:act,ass:heavy} hold, and set
\[
\omega_p:=\begin{cases}\dfrac{p-2}{2(8-p)}, & p\in(4,5),\\[2pt] \tfrac12, & p\ge5,\end{cases}
\qquad\qquad
\gamma_p:=\min\Bigl(\tfrac12,\;1-\tfrac3p\Bigr).
\]
\begin{enumerate}[label=(\roman*),leftmargin=2em]
\item \emph{Signal comparison.} For $B$-spread $w^*,w_\perp$ and all $\rho\in[0,1]$, with $w=\rho w^*+\sqrt{1-\rho^2}\,w_\perp$,
$\bigl|\Sg(w,w^*)-\SG(\rho)\bigr|\le C(\sigma)\,(1+\beta_p)\,(B\vee1)\,d^{-\omega_p}$.
\item \emph{Delocalization.} \Cref{lem:deloc} holds with $\sqrt{\log(dT/\delta)/d}$ replaced by $d^{-\gamma_p}\log^{C}(dT/\delta)$, with probability $1-\delta-C_p\,d^{-(p-4)/4}\log^{C}d$.
\item \emph{Convergence.} \Cref{thm:main,thm:symmetric} hold under \cref{ass:heavy} in place of boundedness, at the rate $T=O(d\,\mathrm{polylog}(d/\varepsilon))$, with probability $1-\delta-C_p\,d^{-(p-4)/4}\log^{C}d$. In particular, unit-variance Student-$t_\nu$ inputs with $\nu>4$ are covered, including the Student-$t_5$ inputs of \cref{app:experiments}.
\end{enumerate}
\end{proposition}

\begin{proof}
\emph{(i) Signal comparison.} For $p\ge5$, $\beta_5\le1+\beta_p$ and \cref{lem:wl} applies verbatim. For $p\in(4,5)$, fix a truncation level $\vartheta_d\ge1$ and replace each component by its truncated standardization
\[
\hat x_i:=\frac{x_i\mathbf 1\{|x_i|\le\vartheta_d\}-m_i}{s_i},
\qquad
|m_i|\le\beta_p\vartheta_d^{1-p},
\qquad
|1-s_i^2|\le2\beta_p\vartheta_d^{2-p},
\qquad
|\hat x_i|\le2\vartheta_d ,
\]
which restores the normalizations of \cref{ass:input} (the bound on $|1-s_i^2|$ uses $m_i^2\le\beta_p\vartheta_d^{2-p}$, valid once $\vartheta_d^p\ge\beta_p$, i.e.\ for $d\ge d_0$). Three estimates combine.

(1) \emph{Replacement.} $\|x_i-\hat x_i\|_2\le C\beta_p^{1/2}\vartheta_d^{1-p/2}$, and since $F_\rho$ has derivatives of quadratic growth (\cref{lem:frho}), Cauchy--Schwarz with fourth moments gives
\[
\bigl|\E F_\rho(u,\xi)-\E F_\rho(\hat u,\hat\xi)\bigr|\;\le\;C(\sigma)(1+\beta_4)\,\beta_p^{1/2}\,\vartheta_d^{1-p/2} .
\]

(2) \emph{Truncated comparison.} The truncated inputs are bounded by $2\vartheta_d$, so their fifth moments obey $\hat\beta_5\le(2\vartheta_d)^{5-p}\beta_p$, and \cref{lem:wl} gives a comparison error $C(\sigma)(1+\beta_p)\,\vartheta_d^{5-p}\,B/\sqrt d$.

(3) \emph{Balance.} The choice $\vartheta_d=(\sqrt d/(B\vee1))^{2/(8-p)}$ equalizes (1) and (2) at $C(\sigma)(1+\beta_p)(B\vee1)^{(p-2)/(8-p)}d^{-\omega_p}$, and $(p-2)/(8-p)\le1$ on $(4,5]$.

\emph{(ii) Delocalization.} Five modifications to \cref{app:deloc}.

(1) \emph{Truncation.} Truncate coordinates at $\vartheta_c:=(8\beta_p\,dT/\delta)^{1/p}\asymp d^{2/p}$ and the projections $u_t,v_t$ at $\vartheta_u:=(C\beta_p T/\delta)^{1/p}\asymp d^{1/p}$. By Markov with $p$ moments and Rosenthal's inequality ($\E|u_t|^p\le C(p)(1+\beta_p)$ uniformly on the sphere), each union bound contributes failure probability $\delta/8$. Add the norm event $\{\|x_t\|^2\le2d\ \forall t\le T\}$. By the Fuk--Nagaev inequality applied to $\sum_i(x_{t,i}^2-1)$, its complement has probability at most $C_Td\cdot d^{1-p/2}=C_Td^{2-p/2}$, the dominant polynomial term for $p\le8$.

(2) \emph{Weight window.} The compensated sums controlling $\sum_t|z_t|$ are bounded by Burkholder's inequality at exponent $q=p/2$ instead of Freedman, with failure probability $Cd^{-p/4}$, and the window $[e^{-\Lambda},e^{\Lambda}]$ is unchanged.

(3) \emph{Coordinate drift.} The bound of Step 3 used the Lagrange remainder with $|\zeta_j|\le K$. The integral form of the Taylor remainder with $\E|x_{t,j}|^3\le\beta_3\le1+\beta_p$ gives the same self-referential bound with $C_g=C(1+\beta_3)L^2$, and the truncation-removal correction is $O(d^{-1/2})$ as before.

(4) \emph{Martingale part.} Freedman applies to the truncated increments, now with range
\[
\bar b=C\eta e^{\Lambda}L^2\vartheta_u\vartheta_c\asymp d^{3/p-1}\,\mathrm{polylog}
\]
and unchanged conditional variance $O(\eta^2)$, so the deviation becomes
\[
|N_{t,j}|\;\le\;C\Bigl(\sqrt{\log(d/\delta)/d}\;+\;d^{3/p-1}\log(d/\delta)\Bigr)\;=\;d^{-\gamma_p}\log^{C}(dT/\delta) .
\]

(5) \emph{Gr\"onwall.} Unchanged. Collecting failure probabilities gives
\[
\delta+C_p\bigl(d^{2-p/2}+d^{-p/4}\bigr)\log^C d\;\le\;\delta+C_p\,d^{-(p-4)/4}\log^Cd .
\]

\emph{(iii) Convergence.} On the delocalization event, along the trajectory,
\[
B_t:=\sqrt d\,\|w_t\|_\infty\;\le\;C(B{+}1)\,d^{1/2-\gamma_p}\log^C(dT/\delta),
\]
so by (i) the signal comparison error along the trajectory is $o(1)$ if and only if $\tfrac12-\gamma_p<\omega_p$. For $p\in(4,5)$ this reads
\[
\frac{6-p}{2p}\;<\;\frac{p-2}{2(8-p)}
\;\iff\;(6-p)(8-p)<p(p-2)
\;\iff\;48<12p :
\]
$p>4$. For $p\ge5$ it reads $\tfrac3p-\tfrac12<\tfrac12$, i.e.\ $p>3$. Phase 1 then runs as in \cref{app:sgd} with one change. The martingale $\sum_{t<T_1}M_t$ has conditionally $L^{p/2}$-bounded increments of scale $\eta$, and Burkholder at exponent $q=p/2$ bounds the deviation probability by $C(q)(T_1\eta^2)^{q/2}\rho_\star^{-q}=O(d^{-p/4})$, replacing $e^{-\Omega(d)}$. Phase 2 is unchanged, since local strong convexity and the strong-growth property use only fourth moments, and \citet{vaswani2019fast} gives geometric convergence of the conditional expectation on the good event, converted to a probability bound by Markov. The thresholds inflate by $\mathrm{polylog}$ factors through $\vartheta_u\vartheta_c$, absorbed into $d\ge d_0\,\mathrm{polylog}$.

For Student-$t_\nu$ with $\nu>4$, every $p<\nu$ is admissible, and the constants depend on $\nu-p$. At $p=4$, $\omega_p$, $\gamma_p-\tfrac14$, and the confidence exponent all vanish. The population lemmas and the strong-growth bound already use four moments, so \cref{ass:heavy} with $p>4$ appears to be the natural boundary of the present analysis.
\end{proof}

Empirically, heavy tails produce no new phenomena at moderate dimension. Under unit-variance Student-$t_5$ inputs at $d=2048$, $\eta=0.5/d$, GELU, the iterate incoherence $\sqrt d\,\|w_t\|_\infty$ stays within $12\%$ of its initialization value over $4d$ steps for both spread and one-sparse targets, off-support coordinates of the sparse run stay at the initialization scale, and the correlation grows at the Gaussian rate, consistent with the signal measurements of \cref{tab:signal} (script in supplement).

\section{Experimental Details}
\label{app:experiments}

All population-signal estimates use $n=10^5$ i.i.d.\ samples per point and $15$ independent trials, and uncertainties are $\pm1$ SEM. Directions are drawn by normalizing standard Gaussian vectors, with $w_\perp$ obtained by projection and renormalization, and are held fixed across the trials of each setting, so trial averaging reduces only Monte Carlo noise. The distributions are Rademacher, uniform on $[-\sqrt3,\sqrt3]$, standard Gaussian, centered exponential ($\kappa_3=2$), Student-$t_5$ rescaled to unit variance (covered by \cref{prop:heavy}). The activation is GELU. The theoretical prediction at $\rho=0$ is $-\E[\sigma'(g)]\cdot c_1^*$, with both factors estimated from $2\times10^6$ samples. For GELU the prediction is also available in closed form, with $\E[\sigma'(g)]=\E[\Phi(g)]+\E[g\varphi(g)]=\tfrac12$, and $c_1^*=\E[v^2\Phi(v)]=\tfrac12$ for every symmetric unit-variance projection (\cref{rem:geluc1}), so the prediction equals $-\tfrac14$ for the four symmetric laws. The tables report the Monte Carlo estimates, which are needed for the asymmetric law because $c_1^*$ depends on $d$ there (\cref{rem:geluc1}). Measured against $-\tfrac14$, the symmetric-law errors change by at most $7\times10^{-4}$ and no ordering changes.

\begin{table}[h]
\centering
\begin{tabular}{llrrrr}
\toprule
Distribution & $\kappa_3$ & $d$ & $\Sg(0)$ & prediction & $|\mathrm{err}|$ \\
\midrule
Rademacher & 0 & 10 & $-0.2481$ & $-0.2507$ & $0.0026$ \\
 & & 100 & $-0.2501$ & $-0.2504$ & $0.0004$ \\
 & & 1000 & $-0.2509$ & $-0.2499$ & $0.0010$ \\
Uniform & 0 & 10 & $-0.2553$ & $-0.2503$ & $0.0050$ \\
 & & 100 & $-0.2501$ & $-0.2505$ & $0.0004$ \\
 & & 1000 & $-0.2502$ & $-0.2505$ & $0.0003$ \\
Gaussian & 0 & 10 & $-0.2507$ & $-0.2504$ & $0.0003$ \\
 & & 1000 & $-0.2497$ & $-0.2495$ & $0.0002$ \\
Exponential & 2 & 10 & $-0.2580$ & $-0.2280$ & $0.0299$ \\
 & & 100 & $-0.2449$ & $-0.2445$ & $0.0003$ \\
 & & 1000 & $-0.2511$ & $-0.2498$ & $0.0013$ \\
Student-$t_5$ & 0 & 10 & $-0.2351$ & $-0.2500$ & $0.0149$ \\
 & & 1000 & $-0.2507$ & $-0.2502$ & $0.0005$ \\
\bottomrule
\end{tabular}
\caption{Signal at $\rho=0$ vs the prediction $-\E[\sigma'(g)]\,c_1^*$. Monte Carlo uncertainty is ${\approx}5\times10^{-4}$ ($\pm1$ SEM). For symmetric laws the error sits at the noise floor for $d\ge100$. At $d=10$ the fourth-moment remainder of \cref{lem:stein} is visible and ordered as its $(1+\beta_4)$ prefactor predicts across the non-Gaussian symmetric laws (Rademacher $\beta_4=1$ $<$ uniform $\beta_4=1.8$ $<$ Student-$t_5$ $\beta_4=9$, with the Gaussian, the zero-bias fixed point, below all three). The asymmetric law shows the predicted $O(\beta_3/\sqrt d)$ skewness correction, an order of magnitude larger still at $d=10$ and decaying with dimension.}
\label{tab:signal}
\end{table}

\paragraph{Skewness functional.}
\cref{lem:stein} is verified directly with centered-exponential components and $h=\sigma\sigma'$ for $\sigma=\mathrm{GELU}$. A two-block construction with
\[
w=(\alpha,\dots,\alpha,\beta,\dots,\beta),
\qquad
a=(\gamma,\dots,\gamma,-\gamma',\dots,-\gamma'),
\qquad
\sum_ja_jw_j^2=\Theta(d^{-1/2})\ne0 ,
\]
gives measured-to-predicted agreement within $3.4\%$ ($1.0$ SEM), $2.1\%$ ($0.3$ SEM), and $16\%$ ($2.4$ SEM) at $d=100,400,1600$ respectively ($6\times10^6$, $6\times10^6$, and $1.8\times10^7$ samples, with three seeds pooled per dimension). The $d=1600$ residual is $2.8\times10^{-4}$ in absolute terms, an order of magnitude below the remainder envelope $(1+\beta_4)\sum_j|a_j||w_j|^3\approx5\times10^{-3}$ of \cref{lem:stein}, so the measurements are consistent with the leading skewness term at the precision the envelope allows. The test has limited discriminating power, however, because the envelope exceeds the leading $\Theta(d^{-1/2})$ term itself at all three dimensions. The experiment therefore verifies consistency with \cref{lem:stein} rather than isolating the skewness coefficient. The $16\%$ relative residual at $d=1600$ ($2.4$ SEM) lies within the envelope but above the $d^{-1/2}$ trend of the leading term alone. For Rademacher components ($\kappa_3=0$) the same statistic sits at the Monte Carlo floor, far below the $O(1/d)$ remainder allowance, as the theory requires.

\paragraph{Delocalization.}
The quantity $\sqrt d\,\|w_t\|_\infty$ over $8d$ SGD steps ($\eta=0.5/d$, Rademacher inputs, GELU) stays within a constant multiple of $\sqrt{\log d}$ at $d\in\{256,1024,4096\}$ (Figure 1b). For a sparse target, off-support coordinates satisfy the same bound while on-support coordinates grow to their targets. In the same runs the conjugation weights of \cref{app:deloc} remain in a constant window ($q_t\in[0.47,1.01]$ across all settings) and the unrolling identity $q_Tw_T=w_0-\eta\sum_{s<T}q_sg_s$ holds to machine precision ($<4\times10^{-15}$ in $\ell_\infty$), confirming that Step 1 of the proof is exact rather than approximate.

\paragraph{Figure 2 parameters.}
Figure 2b is an illustrative run at $d=256$, $T=8\times10^4$ steps, $\eta=2/d$ (adversarial activation) and $\eta=0.5/d$ (softplus), three seeds each, from $\rho_0=0.5$. The certification experiment of \cref{prop:traj} uses the larger setting $d=512$, $2.5\times10^5$ steps described in \cref{app:counter}.

\section{Notations}
\label{sec:notation}

\begin{table}[htbp]
\centering
\small
\renewcommand{\arraystretch}{1.25}
\begin{tabular}{@{}ll@{}}
\toprule
\textbf{Symbol} & \textbf{Meaning} \\
\midrule
$d$ & Input dimension \\
$\sph$ & Unit sphere $\{w\in\R^d:\|w\|=1\}$ \\
$w^*\in\sph$ & Unknown target direction \\
$w\in\sph$ & Learned direction (generic iterate) \\
$w_\perp$ & Component orthogonal to $w^*$, with $w=\rho w^*+\sqrt{1-\rho^2}\,w_\perp$ \\
$a$ & Tangential direction $(w^*-\rho w)/\sqrt{1-\rho^2}$, with $a\perp w$ \\
$\rho=w\cdot w^*$ & Correlation (overlap) between $w$ and $w^*$ \\
$e_1$ & First coordinate vector (sparse target) \\
$S^*=\mathrm{supp}(w^*)$ & Support of the target, with $|S^*|\le k$ \\
$B$ & Spread parameter, where $w$ is $B$-spread if $\sqrt d\,\|w\|_\infty\le B$ \\
$B_w=\sqrt d\,\|w\|_\infty$ & Coordinate incoherence of $w$ \\
$P$ & Projection onto the target subspace (multi-index) \\
\bottomrule
\end{tabular}
\caption{Dimensions, geometry, and directions.}
\label{tab:notation-geometry}
\end{table}

\begin{table}[htbp]
\centering
\small
\renewcommand{\arraystretch}{1.25}
\begin{tabular}{@{}ll@{}}
\toprule
\textbf{Symbol} & \textbf{Meaning} \\
\midrule
$x=(x_1,\dots,x_d)$ & Input with independent, mean-zero, unit-variance components \\
$K$ & Almost-sure bound $|x_i|\le K$ (or $\psi_2$/moment analogue) \\
$\kappa_3^{(i)}=\E x_i^3$ & Per-coordinate skewness \\
$\beta_p=\max_i\E|x_i|^p$ & Maximal $p$-th moment across coordinates \\
$g,g_1,g_2\sim N(0,1)$ & Standard Gaussian reference variables \\
$X^z$ & Zero-bias transform of $X$, with $\E[Xg(X)]=\E[g'(X^z)]$ \\
$p^z$ & Density of $X^z$, $p^z(t)=\E[X\mathbf 1\{X>t\}]$ \\
\bottomrule
\end{tabular}
\caption{Inputs and their moments.}
\label{tab:notation-inputs}
\end{table}

\begin{table}[htbp]
\centering
\small
\renewcommand{\arraystretch}{1.25}
\begin{tabular}{@{}ll@{}}
\toprule
\textbf{Symbol} & \textbf{Meaning} \\
\midrule
$u=w^\top x$ & Projection onto the learned direction \\
$v=w^{*\top}x$ & Projection onto the target direction \\
$\xi=a^\top x$ & Projection onto the tangential direction \\
$S_j,V_j$ & Partial sums $u,v$ with the $j$-th coordinate removed \\
$u^{(j,z)},v^{(j,z)}$ & $u,v$ with $x_j$ replaced by its zero-bias version \\
\bottomrule
\end{tabular}
\caption{Projections and derived variables.}
\label{tab:notation-projections}
\end{table}

\begin{table}[htbp]
\centering
\small
\renewcommand{\arraystretch}{1.25}
\begin{tabular}{@{}ll@{}}
\toprule
\textbf{Symbol} & \textbf{Meaning} \\
\midrule
$\sigma$ & Activation, $\sigma\in C^4$, $\sigma'>0$ (or $m_\sigma>0$) \\
$L$ & Bound on $\|\sigma^{(k)}\|_\infty$ ($k\le3$ or $4$) \\
$L_1=\sup\sigma'$, $a=\inf\sigma'$ & Extremes of the derivative (convex case) \\
$m_\sigma=\inf\E[\sigma'(u)\sigma'(v)]$ & Uniform positivity constant \\
$c_1^*=\E[v\,\sigma(v)]$ & Generalized first Hermite coefficient \\
$H(u,v)$ & $(\sigma(u)-\sigma(v))\sigma'(u)$, the gradient integrand \\
$h(t),h_t$ & Test function / scalar gradient factor $(\sigma(u_t)-\sigma(v_t))\sigma'(u_t)$ \\
$\Lambda_\sigma(R)$ & Second-derivative envelope of $H$ over $|v|\le R$ \\
\bottomrule
\end{tabular}
\caption{Activation and its functionals.}
\label{tab:notation-activation}
\end{table}

\begin{table}[htbp]
\centering
\small
\renewcommand{\arraystretch}{1.25}
\begin{tabular}{@{}ll@{}}
\toprule
\textbf{Symbol} & \textbf{Meaning} \\
\midrule
$\Sg(w,w^*)$ & Learning signal $\E[(\sigma(u)-\sigma(v))\sigma'(u)\,\xi]$ \\
$\SG(\rho)$ & Gaussian comparison signal \\
$\Sg_{\rm geo}(\rho)$ & Geodesic (delocalized-limit) signal \\
$E$ & Non-Gaussian signal remainder in \eqref{eq:decomp} \\
$\mathcal L(\rho),\mathcal L(w)$ & Geodesic / population loss \\
$\alpha_{\min}$ & Gaussian signal floor \\
$\mu,\kappa$ & Local strong-convexity constant and condition number \\
$\nu$ & Curvature measure of a convex activation, $\sigma'=a+\nu((-\infty,t])$ (\cref{app:convex}) \\
\bottomrule
\end{tabular}
\caption{Signal and loss.}
\label{tab:notation-signal}
\end{table}

\begin{table}[htbp]
\centering
\small
\renewcommand{\arraystretch}{1.25}
\begin{tabular}{@{}ll@{}}
\toprule
\textbf{Symbol} & \textbf{Meaning} \\
\midrule
$w_t$ & Iterate at step $t$ \\
$g_t=h_tx_t$ & Stochastic gradient \\
$r_t=\|w_t-\eta g_t\|$ & Projection normalizer \\
$\eta=c/d$ & Step size \\
$T=C_Td$ & Horizon \\
$q_t=\prod_{s<t}r_s$ & Predictable conjugation weights \\
$Y_t=q_tw_t$ & Linearized (unprojected) iterate \\
$\mathcal F_t$ & Filtration $\sigma(w_0,x_0,\dots,x_{t-1})$ \\
$\bar g_{t,j},M_{t,j}$ & Conditional drift / martingale part of coordinate $j$ \\
$\vartheta,\tau_q$ & Truncation level and weight stopping time in \cref{app:deloc} \\
$\tau$ & Hitting time of $\{\rho\ge1-\delta_\rho\}$ in \cref{thm:main} \\
$\delta,\delta_\rho$ & Failure probability and correlation buffer \\
\bottomrule
\end{tabular}
\caption{SGD dynamics.}
\label{tab:notation-sgd}
\end{table}

\end{document}